\documentclass[10pt,twocolumn,letterpaper]{article}

\usepackage[pagenumbers]{style}
\usepackage{multirow}
\usepackage{colortbl}
\usepackage{algorithm}
\usepackage{algpseudocode}
\definecolor{mygray}{gray}{.92}
\definecolor{ForestGreen}{RGB}{34,139,34}
\newcommand{\fg}[1]{\textcolor{ForestGreen}{\textbf{#1}}}
\newcommand{\gr}[1]{\textcolor{gray}{#1}}
\algrenewcommand\algorithmicrequire{\textbf{Require:}}
\algrenewcommand\algorithmicensure{\textbf{Ensure:}}

\definecolor{linkblue}{rgb}{0.21,0.49,0.74}
\usepackage[pagebackref,breaklinks,colorlinks,allcolors=linkblue]{hyperref}

\title{NOVATE: Closed-Loop Rate--Distortion Optimization for Training-Free Video Token Compression}

\author{Haoyu Tong\textsuperscript{1,}\thanks{Equal contribution.}\qquad
Xintong Lu\textsuperscript{1,}\footnotemark[1]\qquad
Xiangpeng Li\textsuperscript{1,}\thanks{Corresponding author.}\qquad
Deqiang Ouyang\textsuperscript{1}\qquad
Ying Xu\textsuperscript{2}\\[0.4em]
\textsuperscript{1}Chongqing University\qquad
\textsuperscript{2}National Key Laboratory of Intelligent Spatial Information Processing}

\makeatletter
\renewcommand\paragraph{\@startsection{paragraph}{4}{\z@}{1.2ex \@plus 0.3ex \@minus 0.2ex}{-1em}{\normalfont\normalsize\bfseries}}
\makeatother
\begin{document}
\maketitle
\begin{abstract}
Video large language models (VideoLLMs) achieve strong video understanding performance, but their dense visual tokens make inference computationally expensive.
Existing training-free token compression methods are often limited by inflexible token allocation and inaccurate redundancy estimation.
Similar challenges arise in lossy source coding, where rate--distortion optimization guides bit allocation and coding decisions to control information loss under a limited bit budget.
Inspired by this principle, we propose \textbf{NOVATE}, a training-free framework that formulates video token compression as feature-distortion minimization under a fixed token budget.
Specifically, \textbf{Closed-loop Frame-level Budget Allocation (CFBA)} initializes frame budgets from temporal change and refines them with feedback from the retained history, and \textbf{Distortion-guided Token Selection (DTS)} selects the tokens with the highest omission cost.
We evaluate NOVATE on three VideoLLMs and four benchmarks.
With only $\mathbf{10\%}$ of the visual tokens, NOVATE preserves $\mathbf{98.1\%}$ and $\mathbf{95.8\%}$ of the original performance of LLaVA-OneVision-7B and LLaVA-Video-7B, the highest among the compared methods.
\end{abstract}

\begin{figure}[t]
  \centering
  \includegraphics[width=\linewidth]{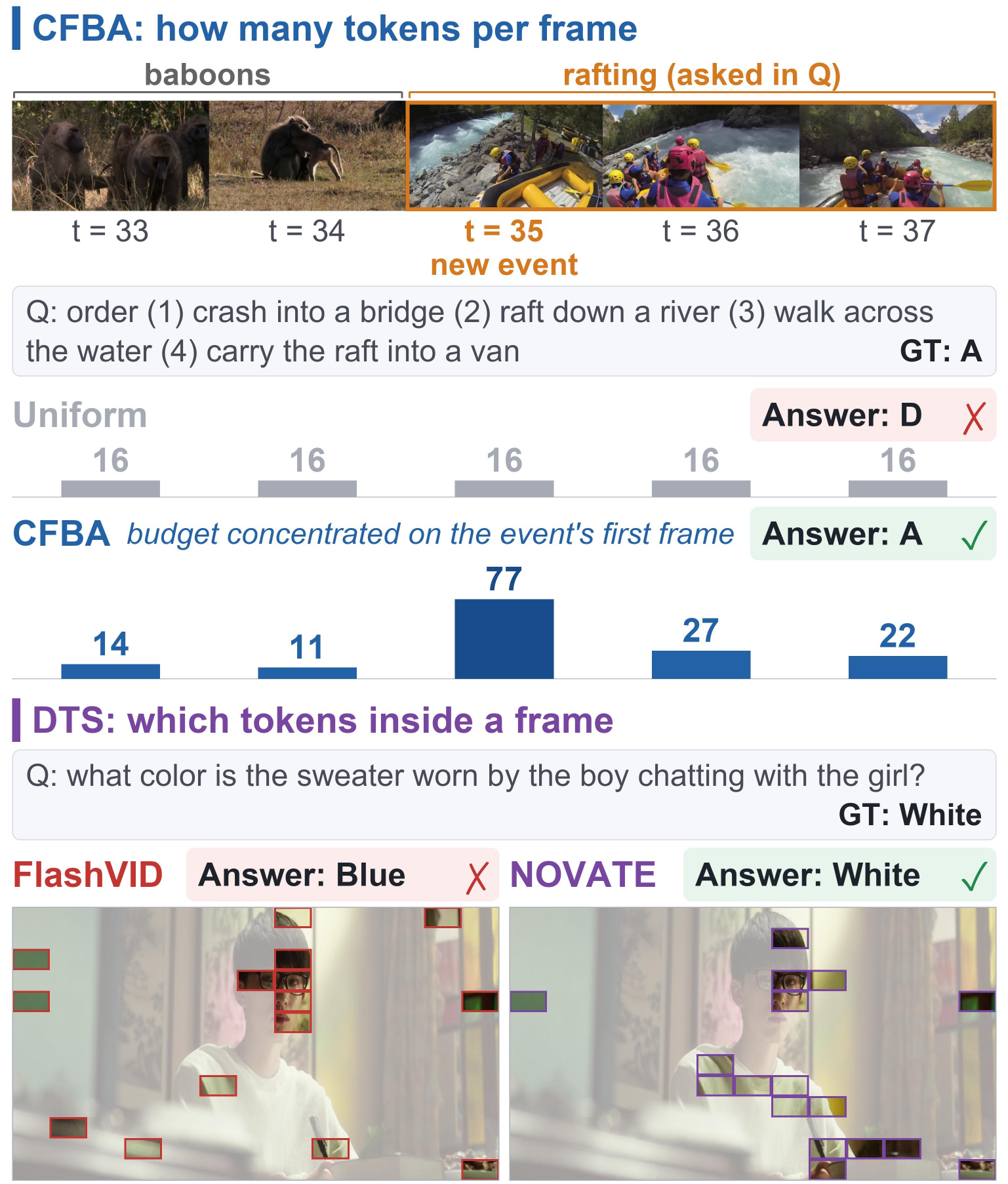}
  \caption{MLVU cases on LLaVA-Video-7B ($K{=}1024$ over $64$ frames). \textbf{Top.} CFBA assigns more tokens to the onset of a
new event ($t{=}35$) than uniform allocation does.
\textbf{Bottom.} DTS retains the sweater needed to answer the
question, while FlashVID misses it.}
  \label{fig:teaser}
\end{figure}

\section{Introduction}
\label{sec:intro}

\begin{figure*}[t]
 \centering
 \includegraphics[width=\textwidth]{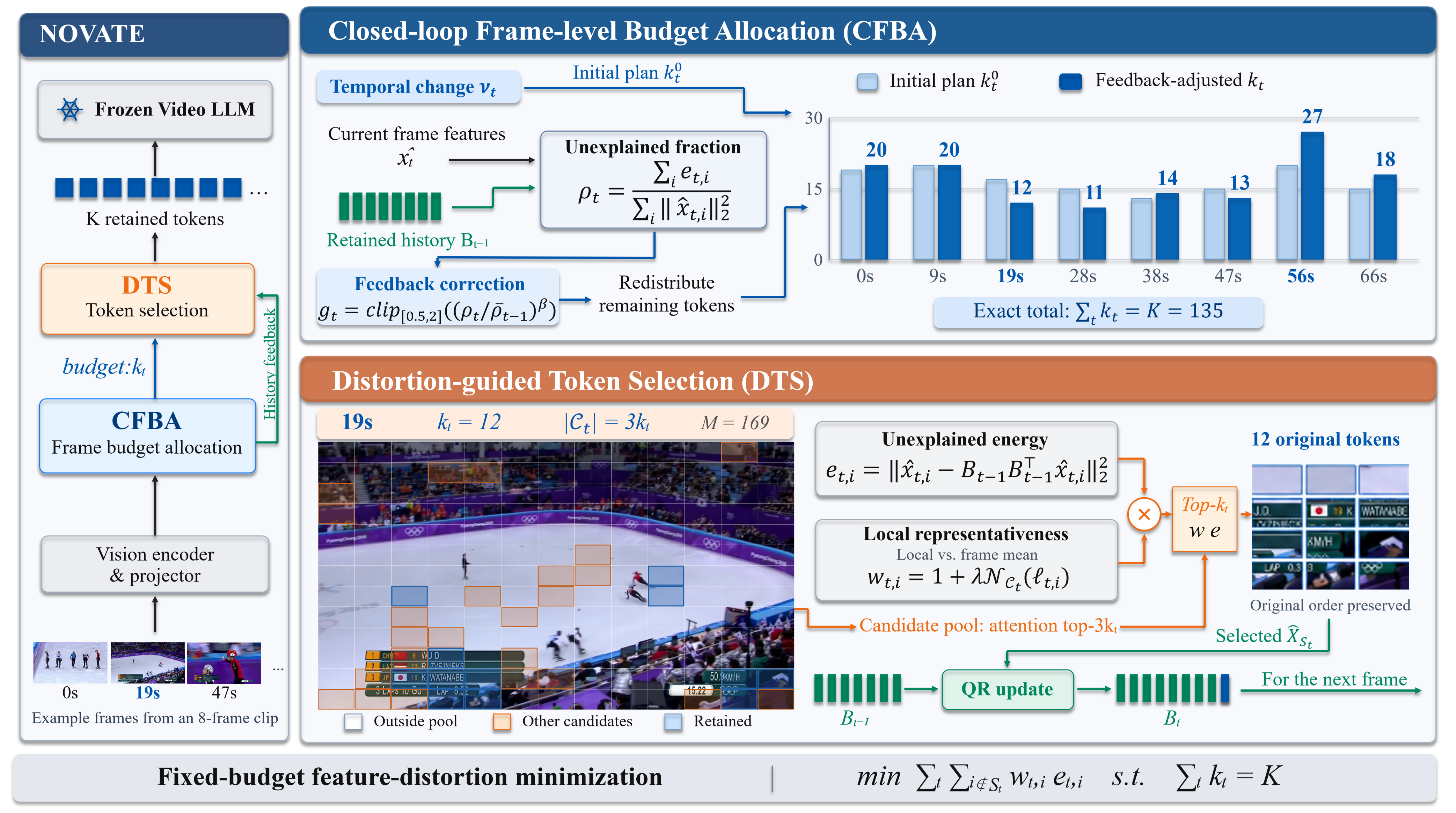}
 \caption{\textbf{Overview of NOVATE.}
\textbf{Left.} NOVATE compresses visual tokens before feeding them to
a frozen VideoLLM.
\textbf{Top right.} CFBA initializes frame budgets from temporal
change and refines them using feedback from the retained history
while keeping the total budget fixed.
\textbf{Bottom right.} DTS ranks attention-based candidates by
weighted unexplained energy, retains the top $k_t$ tokens, and
updates the history for the next frame.}
 \label{fig:framework}
\end{figure*}

Video large language models (VideoLLMs)~\cite{liu2023llava,maaz2024videochatgpt,lin2024videollava,li2024llavaov,zhang2024llavavideo,bai2025qwen25vl,bai2025qwen3vl} have demonstrated strong capabilities in video understanding, but processing dense visual token sequences incurs substantial computational and memory costs. The key challenge is to preserve essential visual information using few visual tokens, making the choice of \textbf{which tokens to retain} especially important. Training-free token compression methods~\cite{chen2024fastv,bolya2023tome,tao2025dycoke,shen2025fastvid,fan2026flashvid} have emerged as a promising solution to alleviate this burden. However, they often struggle to balance information preservation and token reduction, revealing the following limitations:

\textbf{(1) Inflexible token allocation. }
Many existing methods allocate a uniform token budget across frames. Consequently, redundant frames may retain excessive tokens, while information-rich frames receive insufficient budgets. In Fig.~\ref{fig:teaser} (top), a new event begins at $t{=}35$ whose content differs sharply from the preceding frames. Yet uniform allocation gives this event the same budget as the preceding redundant frames, failing to reflect the sharp change in visual content.

\textbf{(2) Inaccurate redundancy estimation.}
Existing methods often identify redundant visual tokens using attention scores or feature similarity, which do not measure whether the tokens already kept can represent a token's content. Consequently, critical visual information may be discarded, while redundant tokens are unnecessarily retained. In Fig.~\ref{fig:teaser} (bottom), FlashVID retains background tokens but misses the sweater needed to answer the question.

Image and video coding face analogous decisions about how many bits
to allocate to each coding unit and which coding mode to use, where rate--distortion optimization guides both decisions under a limited
bit budget~\cite{shannon1959coding,sullivan1998rate}, motivating us
to couple frame-budget allocation with token selection.

With this insight, we propose \textbf{NOVATE}, a training-free framework
that formulates video token compression as feature-distortion
minimization under a fixed token budget.
It has two modules:
\textbf{(1) Closed-loop Frame-level Budget Allocation (CFBA)}
initializes frame budgets from temporal change
and refines them with feedback from the retained history, and
\textbf{(2) Distortion-guided Token Selection (DTS)} keeps, inside an attention-based candidate pool, the tokens with the highest omission cost, i.e., unexplained energy weighted by local representativeness.
Both modules use the same retained history, which the selected tokens
update.

Our main contributions are as follows:
\begin{itemize}
\item We formulate video token compression as \textbf{feature-distortion minimization under a fixed token budget}, where the distortion is the unexplained energy of the discarded tokens, i.e., the feature content that the retained history cannot represent.

\item We propose \textbf{NOVATE}, a training-free framework that uses the unexplained energy both to refine frame budgets (\textbf{CFBA}) and to select tokens (\textbf{DTS}).

\item Across three VideoLLMs and four benchmarks, NOVATE has the highest average among the compared training-free compressors at keep rates of $15\%$ and below. For example, it preserves $\mathbf{98.1\%}$ of LLaVA-OneVision-7B's original performance and $\mathbf{95.8\%}$ of LLaVA-Video-7B's original performance with only $\mathbf{10\%}$ of the visual tokens.
\end{itemize}

\section{Related Work}
\label{sec:related}

\paragraph{Token Compression for VideoLLMs.}
Video token compression exploits spatial and temporal redundancy to
shorten the LLM input.
Image-level methods merge similar tokens in the vision
encoder~\cite{bolya2023tome,yang2025visionzip} or prune them inside the
LLM using text-to-visual attention~\cite{chen2024fastv}.
For video, training-based models learn compact tokens through
text-guided context~\cite{li2024llamavid} or dynamic
clustering~\cite{jin2024chatunivi}, whereas training-free methods reduce
redundancy at inference by merging temporally similar
tokens~\cite{tao2025dycoke,fu2025framefusion}, combining segmentation or
clustering with pruning~\cite{shen2025fastvid,shao2025holitom,huang2025prunevid},
or selecting representative tokens based on attention and diversity,
optimal transport, or temporal differences~\cite{fan2026flashvid,li2026aot,luo2026stsimdiff}.
Beyond token selection, other methods allocate budgets across frames
based on informational uniqueness~\cite{yuan2026unicomp}, trajectory
curvature~\cite{lin2026vcast}, or temporal novelty~\cite{park2026dynatok}.
ApET~\cite{ma2026apet} scores tokens by low-rank approximation error
but does not adaptively allocate budgets across frames.
Closest to our work, GleanVID~\cite{yang2026gleanvid} couples
novelty-based allocation with token selection based on local
representativeness and complementarity to the retained-token subspace.
GleanVID fixes frame budgets from temporal novelty before selection.
NOVATE instead uses the subspace residual to measure unexplained energy
and feeds that energy back into frame allocation based on the tokens
actually retained.

\paragraph{Rate--Distortion and History-Conditioned Compression.}
Rate--distortion theory characterizes the tradeoff between coding rate
and reconstruction distortion~\cite{shannon1959coding}. Image and video
codecs use this tradeoff to guide bit allocation and mode
selection~\cite{sullivan1998rate}.
Predictive coding represents visual input through prediction
errors~\cite{rao1999predictive}, while SURGE applies a similar idea to
video token compression by retaining tokens that are hard to predict
from recent token history~\cite{tang2026surge}.
NOVATE combines these ideas by using the retained-token fraction as a
proxy for coding rate and the total weighted unexplained energy of
discarded tokens as a proxy for reconstruction distortion.

\section{Method}
\label{sec:method}

As shown in Fig.~\ref{fig:framework}, NOVATE formulates pre-LLM
compression as minimizing the unexplained energy of discarded tokens
under a fixed budget (Sec.~\ref{sec:formulation}).
CFBA allocates tokens to each frame (Sec.~\ref{sec:cfba}), and DTS
selects them (Sec.~\ref{sec:dts}).
The selected tokens update the retained history that guides both
modules on later frames.

\subsection{Problem Formulation}
\label{sec:formulation}

Let $\mathbf X=\{\mathbf x_{t,i}\}$ denote the visual features of
$T\ge2$ sampled frames, with $M$ tokens per frame and
$\mathbf x_{t,i}\in\mathbb R^d$.
For $t\in\{0,\ldots,T-1\}$, the index set $S_t\subseteq\mathcal F_t=\{1,\ldots,M\}$ identifies the retained tokens, and $k_t=|S_t|$ is the frame budget. We use the retained token count as a rate proxy and require exactly $K$ tokens over the video, where $0\le K\le TM$.

\paragraph{Distortion measured against the retained history.}
To decide what can be discarded, we need a distortion measure that
depends on the compressed output itself. Discarding a
token should therefore be costly only when the tokens already kept cannot
represent its content.
GleanVID~\cite{yang2026gleanvid} provides a convenient way to
measure this. It scores each token by its residual with respect to
the span of previously selected tokens, after suppressing the feature
component shared by the whole video.
We adopt this measurement and build our objective on it.
Specifically, let $\hat{\mathbf x}_{t,i}$ be the debiased
feature, obtained by subtracting the mean feature of the video
(Appendix).
Let $\mathcal H_{t-1}$ contain the debiased features of all tokens
retained before frame $t$, with orthonormal basis $\mathbf B_{t-1}$
(empty for $t=0$). The unexplained energy of a token is then
\begin{equation}
 e_{t,i}=\left\|\hat{\mathbf x}_{t,i}
 -\mathbf B_{t-1}\mathbf B_{t-1}^{\top}
  \hat{\mathbf x}_{t,i}\right\|_2^2,
 \label{eq:energy}
\end{equation}
which is the squared error of its best linear representation by the
retained history. GleanVID uses this residual to rank tokens inside a
budget fixed beforehand. In NOVATE, by contrast, it is the shared
quantity that defines the objective, drives the frame-budget feedback
and scores tokens.

\paragraph{Feature-distortion minimization.}
Discarding a token loses its unexplained energy. With positive weights
$w_{t,i}$ and a candidate pool $\mathcal C_t(k_t)\subseteq\mathcal F_t$, both defined
by DTS (Sec.~\ref{sec:dts}), we call $w_{t,i}e_{t,i}$ the omission cost of a token,
and the distortion of frame $t$ sums it over the discarded tokens:
\begin{equation}
 D_t(S_t\mid\mathcal H_{t-1})
 =\sum_{i\in\mathcal F_t\setminus S_t}w_{t,i}e_{t,i}.
 \label{eq:frame_distortion}
\end{equation}
Inspired by the rate--distortion principle~\cite{shannon1959coding},
we then minimize this proxy under a fixed token budget:
\begin{equation}
 \begin{aligned}
 \min_{\{k_t,S_t\}}\quad&
 \sum_{t=0}^{T-1}D_t(S_t\mid\mathcal H_{t-1})\\
 \mathrm{s.t.}\quad&
 S_t\subseteq\mathcal C_t(k_t),\quad |S_t|=k_t,\\
 &\sum_{t=0}^{T-1}k_t=K,\quad 0\le k_t\le M.
 \end{aligned}
 \label{eq:objective}
\end{equation}
Eq.~\ref{eq:objective} defines an operational rate--distortion
problem at a fixed token rate $R=K/(TM)$.
In this objective, the budgets $k_t$ and the selections $S_t$ are
optimized together, and earlier selections change the history seen
by later frames. As a result, allocation and selection cannot be
solved independently. We therefore use a sequential approximation, in
which CFBA sets each frame budget from the current history and DTS
then selects tokens under that budget and updates the history. Note
that the distortion measures feature omission, not the language
model's output error.

\subsection{Closed-loop Frame-level Budget Allocation}
\label{sec:cfba}

CFBA initializes frame budgets from temporal change, then refines
them using the unexplained energy in Eq.~\ref{eq:energy} as the
retained history becomes available.

\paragraph{Initial plan.}
Before any token is selected, the history is empty and the energy
carries no allocation signal. Instead, a per-frame temporal-change score $\nu_t$ is normalized into
a share $p_t$ and mixed with a uniform reserve,
\begin{equation}
 k_t^0\approx K\left(\frac{\alpha}{T}+(1-\alpha)p_t\right),
 \label{eq:initial_budget}
\end{equation}
and the result is rounded to integers with $\sum_t k_t^0=K$. The
uniform reserve keeps a minimum share for low-change frames. Any
temporal change measure can supply $\nu_t$, as in prior adaptive
allocation~\cite{park2026dynatok,yang2026gleanvid}. Here, we use a
standardized drop in directional agreement with the history at each
spatial position, and set $\alpha$ by the Gini coefficient of
$\boldsymbol\nu$ (Appendix). The plan only
fixes the relative demand of future frames, while the actual budgets
come from the feedback below.

\paragraph{Feedback from the retained history.}
The feedback step adjusts the plan according to what the retained
tokens actually cover. Before selecting frame $t$, CFBA measures the
unexplained fraction of the frame, the share of its energy that the current history cannot represent:
\begin{equation}
 \rho_t=\frac{\sum_{i=1}^{M}e_{t,i}}
 {\sum_{i=1}^{M}\|\hat{\mathbf x}_{t,i}\|_2^2}.
 \label{eq:feedback}
\end{equation}
Because it is a ratio, $\rho_t$ is comparable across frames with
different feature magnitudes. CFBA compares it with $\bar\rho_{t-1}$, an exponential moving average
of the ratios of earlier frames, $\bar\rho_1=\rho_1$ and
$\bar\rho_t=\eta\,\bar\rho_{t-1}+(1-\eta)\,\rho_t$ with $\eta=0.5$.
Frame $0$ has an empty history and does not enter the average, so
$g_0=g_1=1$. For $t\ge2$, CFBA rescales the initial plan by
\begin{equation}
 g_t=\operatorname{clip}_{[g_{\min},\,g_{\max}]}
 \!\left[\left(\frac{\rho_t}{\bar\rho_{t-1}}\right)^\beta\right]
 \label{eq:correction}
\end{equation}
with $[g_{\min},g_{\max}]=[0.5,2]$.
Consequently, a frame that the retained history explains less well
than recent frames receives more tokens, and a frame already covered
by earlier selections receives fewer.
Moreover, because $\rho_t$ is computed from the tokens actually kept, a
frame whose novel content was discarded earlier is still recognized
as under-represented. With $\beta=0$, CFBA keeps the initial plan $k_t^0$.

\paragraph{Allocation with an exact token budget.}
The corrected weights must finally be converted into integer budgets
that sum to $K$.
To this end, let $K_t^{\rm rem}=K-\sum_{\tau<t}k_\tau$ be the
remaining budget and $A_t=\sum_{\tau>t}k_\tau^0$ the initial demand
of future frames.
For $t<T-1$, frame $t$ receives a share of the remainder proportional
to its corrected demand $g_t k_t^0$:
\begin{equation}
 \widetilde k_t=\operatorname{round}\!\left(
 \frac{K_t^{\rm rem}g_t k_t^0}
 {g_t k_t^0+A_t}\right).
 \label{eq:redistribution}
\end{equation}
This count is then clipped to a feasible interval:
\begin{equation}
 \begin{aligned}
 L_t&=\max\bigl(0,K_t^{\rm rem}-M(T-t-1)\bigr),\\
 U_t&=\min(M,K_t^{\rm rem}),\qquad
 k_t=\operatorname{clip}_{[L_t,U_t]}(\widetilde k_t).
 \end{aligned}
 \label{eq:budget_bounds}
\end{equation}
The upper bound respects the frame capacity and the remaining budget.
Meanwhile, the lower bound ensures that future frames can absorb the
remainder, which is assigned to the last frame. Hence $\sum_t k_t=K$
holds exactly (proof in the Appendix).

\begin{algorithm}[t]
\caption{CFBA: Per-frame Budget Allocation}
\label{alg:cfba}
\begin{algorithmic}[1]
\Require $t,T,\hat{\mathbf X}_t,\mathbf B_{t-1},\{k_\tau^0\},
 K_t^{\rm rem},\bar\rho_{t-1}$
\Ensure $k_t,e_t,K_{t+1}^{\rm rem},\bar\rho_t$
\State $e_{t,i}\gets$ Eq.~\ref{eq:energy}, $\forall i\in\mathcal F_t$
\State $\rho_t\gets$ Eq.~\ref{eq:feedback};\;
 $g_t\gets1$;\; $\bar\rho_t\gets\bar\rho_{t-1}$
\State \textbf{if} $t\ge2$ and $\bar\rho_{t-1}>0$ \textbf{then}
 $g_t\gets$ Eq.~\ref{eq:correction}
\If{$t>0$}
 \State Initialize $\bar\rho_1\gets\rho_1$ if $t=1$; otherwise
 $\bar\rho_t\gets\eta\bar\rho_{t-1}+(1-\eta)\rho_t$
\EndIf
\If{$t=T-1$}
 \State $k_t\gets K_t^{\rm rem}$
\Else
 \State $\widetilde k_t\gets$ Eq.~\ref{eq:redistribution};\;
 $k_t\gets$ Eq.~\ref{eq:budget_bounds}
\EndIf
\State $K_{t+1}^{\rm rem}\gets K_t^{\rm rem}-k_t$
\State \Return $k_t,e_t,K_{t+1}^{\rm rem},\bar\rho_t$
\end{algorithmic}
\end{algorithm}

Starting with $\mathbf B_{-1}=\emptyset$, $K_0^{\rm rem}=K$ and $\bar{\rho}$ unset, we alternate Algorithms~\ref{alg:cfba} and~\ref{alg:dts}
frame by frame, using the initial plan above. Denominator guards follow
the Appendix.

\subsection{Distortion-guided Token Selection}
\label{sec:dts}

Once CFBA has fixed $k_t$, the purpose of DTS is to choose the tokens
that minimize Eq.~\ref{eq:frame_distortion} for the current frame.
To this end, DTS restricts selection to an attention-based candidate pool and, within this pool, weights the unexplained energy by how well a token represents its neighborhood.

\paragraph{Attention-based candidate pool.}
\label{sec:gate}
The candidate pool uses encoder attention to exclude tokens that the visual
encoder itself treats as unimportant.
Let $a_{t,i}$ denote the encoder attention of token $i$, aligned with
the visual token grid, and $a_t=(a_{t,1},\ldots,a_{t,M})$, where
$\operatorname{Top}_n(\cdot)$ returns the indices of the $n$ largest
entries. The candidate pool scales with the frame budget:
\begin{equation}
 \mathcal C_t=\operatorname{Top}_{n_t}(a_t),\qquad
 n_t=\min\bigl(M,\max(k_t,\lfloor rk_t\rfloor)\bigr),
 \label{eq:pool}
\end{equation}
where $r$ is a fixed pool ratio. As a result, a frame that CFBA
judges under-represented receives a larger $k_t$ and therefore a
wider pool. In this way, attention limits eligibility, while the
budget controls how strict that limit is. Within the pool, tokens
are ranked only by their omission cost.

\paragraph{Local representativeness as a distortion weight.}
Among tokens with similar unexplained energy, discarding one that
summarizes its spatial neighborhood loses more of the frame than
discarding an isolated outlier. The weight $w_{t,i}$ is introduced
to account for this difference. GleanVID~\cite{yang2026gleanvid}
captures this property with a local representativeness score
$\ell_{t,i}$, which compares a token's similarity to its local
$2\!\times\!2$ mean with its similarity to the frame mean, and we use
the same score. However, GleanVID adds it to the residual as a
separate term. We instead use it to scale the omission cost, so
that it only reorders tokens with unexplained energy:
\begin{equation}
 w_{t,i}=1+\lambda\,\mathcal N_{\mathcal C_t}(\ell_{t,i}),\qquad i\in\mathcal F_t,
 \label{eq:weights}
\end{equation}
where $\mathcal N_{\mathcal C_t}(\ell)=\operatorname{clip}_{[0,1]}\bigl((\ell-\ell^{\min}_t)/(\ell^{\max}_t-\ell^{\min}_t)\bigr)$
uses candidate-pool extrema, with the denominator floored at $10^{-12}$.
For an empty pool, we define $w_{t,i}=1$; constant pool scores give
unit weights within the pool. Zero-energy tokens retain zero scores.

\paragraph{Selection and history update.}
With the pool and weights defined, the selection step solves the
per-frame problem exactly. For fixed history, budget and pool,
Eq.~\ref{eq:frame_distortion} is minimized by
\begin{equation}
 S_t=\operatorname{Top}_{k_t}
 \bigl(\{w_{t,i}e_{t,i}:i\in\mathcal C_t\}\bigr),
 \label{eq:selection}
\end{equation}
because the total weighted energy of the frame is fixed and tokens
outside the pool contribute a constant.
Let $\hat{\mathbf X}_{S_t}\in\mathbb R^{d\times k_t}$ stack the debiased
features $\hat{\mathbf x}_{t,i}$, $i\in S_t$, as columns.
After selection, the debiased features of $S_t$ are orthogonalized
against $\mathbf B_{t-1}$, and the new directions are appended to
form $\mathbf B_t$, which is carried to all later frames without
resets.
This update closes the loop, since it changes both the feedback
$\rho_{t+1}$ used by CFBA and the energies scored by DTS for the next
frame.
Algorithm~\ref{alg:dts} summarizes token selection and history update.
After all frames, the selected original tokens are fed to the LLM in
their original temporal and spatial order.
Note that the exact top-$k_t$ result holds for the per-frame
objective, whereas the complete procedure is a sequential
approximation to Eq.~\ref{eq:objective}.

\begin{algorithm}[t]
\caption{DTS: Token Selection and History Update}
\label{alg:dts}
\begin{algorithmic}[1]
\Require $\mathbf X_t,\hat{\mathbf X}_t,a_t,k_t,e_t,\mathbf B_{t-1}$
 ($k_t,e_t$ from CFBA)
\Ensure $S_t,\mathbf B_t$
\State \textbf{if} $k_t=0$ \textbf{then return} $\emptyset,\mathbf B_{t-1}$
\State $n_t\gets\min(M,\max(k_t,\lfloor rk_t\rfloor))$;\;
 $\mathcal C_t\gets\operatorname{Top}_{n_t}(a_t)$
\State Compute local representativeness $\ell_{t,i}$ from $\mathbf X_t$
\State $w_{t,i}\gets$ Eq.~\ref{eq:weights}, $\forall i\in\mathcal F_t$
\State $S_t\gets\operatorname{Top}_{k_t}
 (\{w_{t,i}e_{t,i}:i\in\mathcal C_t\})$
\State $\mathbf R_t\gets(\mathbf I-\mathbf B_{t-1}
 \mathbf B_{t-1}^{\top})\hat{\mathbf X}_{S_t}$
\State $\mathbf B_t\gets[\mathbf B_{t-1},\operatorname{orth}(\mathbf R_t)]$
 \Comment{Thresholded QR}
\State \Return $S_t,\mathbf B_t$
\end{algorithmic}
\end{algorithm}

\section{Experiments}
\label{sec:experiment}

\subsection{Experimental Settings}
\label{sec:setup}

\begin{table*}[t]
\centering
\caption{Video token compression on two backbones. V-MME: VideoMME overall.
LVB: LongVideoBench. MVB: MVBench. Avg. is the four-benchmark mean, and
Rel. is its percentage of the uncompressed baseline on the same backbone.
\textbf{Bold} marks the best result within each backbone and keep rate.
$^\dagger$Results adopted from the original paper~\cite{yang2026gleanvid}, which reports only the $25\%$ keep rate; its Rel. is computed against the uncompressed baseline reported there.}
\label{tab:main}
\begingroup
\fontencoding{T1}\fontsize{8}{9.4}\selectfont
\setlength{\tabcolsep}{4pt}
\setlength{\aboverulesep}{0pt}\setlength{\belowrulesep}{0pt}
\renewcommand{\arraystretch}{1.2}
\resizebox{0.94\textwidth}{!}{%
\begin{tabular}{l*{6}{c}*{6}{c}}
\toprule[1.2pt]
\multirow{2}{*}{\textbf{Method}}
& \multicolumn{6}{c}{\textbf{LLaVA-OneVision-7B (32 frames)}}
& \multicolumn{6}{c}{\textbf{LLaVA-Video-7B (64 frames)}} \\
\cmidrule(lr){2-7}\cmidrule(lr){8-13}
& \textbf{V-MME} & \textbf{MLVU} & \textbf{LVB} & \textbf{MVB} & \textbf{Avg.$\uparrow$} & \textbf{Rel.$\uparrow$}
& \textbf{V-MME} & \textbf{MLVU} & \textbf{LVB} & \textbf{MVB} & \textbf{Avg.$\uparrow$} & \textbf{Rel.$\uparrow$} \\
\midrule
\gr{Vanilla} & \gr{58.5} & \gr{63.2} & \gr{56.5} & \gr{57.9} & \gr{59.0} & \gr{100.0} & \gr{64.2} & \gr{69.5} & \gr{59.5} & \gr{62.0} & \gr{63.8} & \gr{100.0} \\
\midrule
\rowcolor{mygray}
\multicolumn{13}{c}{\textit{Keep Rate 25\%} \ \fg{($\downarrow$\,75\%)}} \\
\midrule
FastV~\cite{chen2024fastv} & 56.5 & 60.6 & 55.4 & 56.2 & 57.2 & 96.9 & 60.6 & 62.8 & 56.9 & 58.9 & 59.8 & 93.7 \\
FastVID~\cite{shen2025fastvid} & 57.9 & 61.3 & 55.9 & 58.0 & 58.3 & 98.8 & \textbf{63.6} & 68.5 & 57.2 & \textbf{61.3} & 62.7 & 98.3 \\
V-CAST~\cite{lin2026vcast} & 58.6 & 62.9 & 56.4 & 57.4 & 58.8 & 99.7 & 62.7 & 61.6 & 57.3 & 58.0 & 59.9 & 93.9 \\
AOT~\cite{li2026aot} & 57.5 & 61.8 & 56.3 & \textbf{58.7} & 58.6 & 99.3 & 62.4 & 68.1 & 56.2 & 58.8 & 61.4 & 96.2 \\
GleanVID$^\dagger$~\cite{yang2026gleanvid} & \textbf{59.7} & 63.0 & 57.3 & 57.1 & 59.3 & 100.3 & 62.6 & 60.5 & 57.2 & 59.6 & 60.0 & 95.5 \\
FlashVID~\cite{fan2026flashvid} & 59.1 & 62.9 & 57.4 & 58.6 & \textbf{59.5} & \textbf{100.8} & 63.2 & 68.6 & \textbf{58.8} & 61.0 & \textbf{62.9} & \textbf{98.6} \\
\rowcolor{blue!12}
\textbf{NOVATE (ours)} & 58.2 & \textbf{63.4} & \textbf{57.5} & 57.9 & 59.3 & 100.5 & 63.0 & \textbf{69.2} & 58.0 & 60.5 & 62.7 & 98.3 \\
\midrule
\rowcolor{mygray}
\multicolumn{13}{c}{\textit{Keep Rate 20\%} \ \fg{($\downarrow$\,80\%)}} \\
\midrule
FastV~\cite{chen2024fastv} & 55.7 & 59.6 & 56.0 & 55.4 & 56.7 & 96.1 & 59.2 & 61.9 & 56.0 & 58.5 & 58.9 & 92.3 \\
FastVID~\cite{shen2025fastvid} & 57.6 & 61.8 & 56.9 & 57.9 & 58.6 & 99.3 & \textbf{62.9} & 67.3 & 57.3 & \textbf{61.2} & 62.2 & 97.5 \\
V-CAST~\cite{lin2026vcast} & 56.7 & 61.9 & 55.0 & 56.4 & 57.5 & 97.5 & 60.6 & 65.6 & 56.3 & 58.9 & 60.4 & 94.7 \\
FlashVID~\cite{fan2026flashvid} & 58.8 & 63.0 & \textbf{57.6} & \textbf{58.3} & \textbf{59.4} & \textbf{100.7} & 62.1 & 68.3 & 58.8 & \textbf{61.2} & \textbf{62.6} & \textbf{98.1} \\
\rowcolor{blue!12}
\textbf{NOVATE (ours)} & \textbf{59.1} & \textbf{63.6} & 57.0 & 57.7 & \textbf{59.4} & \textbf{100.7} & 61.7 & \textbf{69.1} & \textbf{58.9} & 60.4 & 62.5 & 98.0 \\
\midrule
\rowcolor{mygray}
\multicolumn{13}{c}{\textit{Keep Rate 15\%} \ \fg{($\downarrow$\,85\%)}} \\
\midrule
FastV~\cite{chen2024fastv} & 54.6 & 58.5 & 54.8 & 54.6 & 55.6 & 94.2 & 58.5 & 59.3 & 54.5 & 56.7 & 57.3 & 89.8 \\
FastVID~\cite{shen2025fastvid} & 57.7 & 61.8 & 56.1 & 57.4 & 58.3 & 98.8 & \textbf{62.3} & 66.4 & 56.9 & \textbf{61.3} & 61.7 & 96.7 \\
V-CAST~\cite{lin2026vcast} & 55.8 & 61.6 & 54.2 & 55.5 & 56.8 & 96.3 & 60.6 & 63.5 & 55.5 & 58.2 & 59.5 & 93.3 \\
AOT~\cite{li2026aot} & 56.6 & 60.8 & 55.2 & 57.8 & 57.6 & 97.6 & 62.0 & 66.2 & 55.0 & 57.8 & 60.3 & 94.5 \\
FlashVID~\cite{fan2026flashvid} & \textbf{57.9} & 62.4 & 56.0 & \textbf{57.9} & 58.6 & 99.3 & 61.5 & 67.3 & 57.1 & 60.6 & 61.6 & 96.6 \\
\rowcolor{blue!12}
\textbf{NOVATE (ours)} & 57.7 & \textbf{62.6} & \textbf{57.0} & 57.8 & \textbf{58.8} & \textbf{99.7} & 61.8 & \textbf{68.8} & \textbf{57.4} & 60.2 & \textbf{62.1} & \textbf{97.3} \\
\midrule
\rowcolor{mygray}
\multicolumn{13}{c}{\textit{Keep Rate 10\%} \ \fg{($\downarrow$\,90\%)}} \\
\midrule
FastV~\cite{chen2024fastv} & 52.7 & 57.3 & 52.4 & 52.7 & 53.8 & 91.2 & 55.8 & 57.9 & 53.6 & 55.0 & 55.6 & 87.1 \\
FastVID~\cite{shen2025fastvid} & \textbf{57.2} & 61.4 & \textbf{55.7} & 56.8 & 57.8 & 98.0 & 59.8 & 63.4 & \textbf{56.9} & \textbf{60.2} & 60.1 & 94.2 \\
V-CAST~\cite{lin2026vcast} & 54.6 & 60.6 & 52.3 & 53.9 & 55.4 & 93.9 & 57.7 & 59.9 & 53.3 & 56.2 & 56.8 & 89.0 \\
AOT~\cite{li2026aot} & 56.1 & 60.6 & 54.2 & \textbf{57.0} & 57.0 & 96.6 & \textbf{61.2} & 63.5 & 54.7 & 59.4 & 59.7 & 93.6 \\
FlashVID~\cite{fan2026flashvid} & 56.8 & 61.4 & 55.2 & \textbf{57.0} & 57.6 & 97.6 & 59.9 & 66.4 & 56.4 & 59.6 & 60.6 & 95.0 \\
\rowcolor{blue!12}
\textbf{NOVATE (ours)} & 56.7 & \textbf{62.8} & 55.2 & 56.8 & \textbf{57.9} & \textbf{98.1} & 60.4 & \textbf{68.2} & 56.4 & 59.4 & \textbf{61.1} & \textbf{95.8} \\
\bottomrule[1.2pt]
\end{tabular}}
\endgroup
\end{table*}

\paragraph{Benchmarks.}
We evaluate on VideoMME~\cite{fu2025videomme} ($2{,}700$ questions, overall score),
MLVU~\cite{zhou2025mlvu} (dev, $2{,}174$ questions, official M-Avg),
LongVideoBench~\cite{wu2024longvideobench} (validation, $1{,}337$ questions) and
MVBench~\cite{li2024mvbench} ($4{,}000$ questions, mean over $20$ tasks), with subtitles disabled.

\paragraph{Baselines.}
We compare against five training-free compressors: FastV~\cite{chen2024fastv}, FastVID~\cite{shen2025fastvid},
FlashVID~\cite{fan2026flashvid}, AOT~\cite{li2026aot} and V-CAST~\cite{lin2026vcast}.
We also include the concurrent GleanVID~\cite{yang2026gleanvid}, using the results reported in its paper.
The frame-scaling study on Qwen3-VL (Sec.~\ref{sec:frames}) compares FastV, AOT, V-CAST and FlashVID, and additionally UniComp~\cite{yuan2026unicomp}.

\paragraph{Implementation details.}
All experiments use \textit{lmms-eval}~\cite{zhang2025lmmseval}. We evaluate LLaVA-OneVision-7B~\cite{li2024llavaov} with $32$ frames and
LLaVA-Video-7B~\cite{zhang2024llavavideo} with $64$ frames. NOVATE uses $r=3$ and $\beta=\lambda=1$ throughout and adds no learnable parameters. All baselines except GleanVID use their official code, with the settings given in the Appendix.

\subsection{Main Results}
\label{sec:main_results}

Table~\ref{tab:main} compares compressors on four benchmarks across
two backbones. Results are compared within each backbone and
nominal keep rate, and realized token budgets are reported in the
Appendix.

\begin{figure*}[t]
  \centering
  \includegraphics[width=\textwidth]{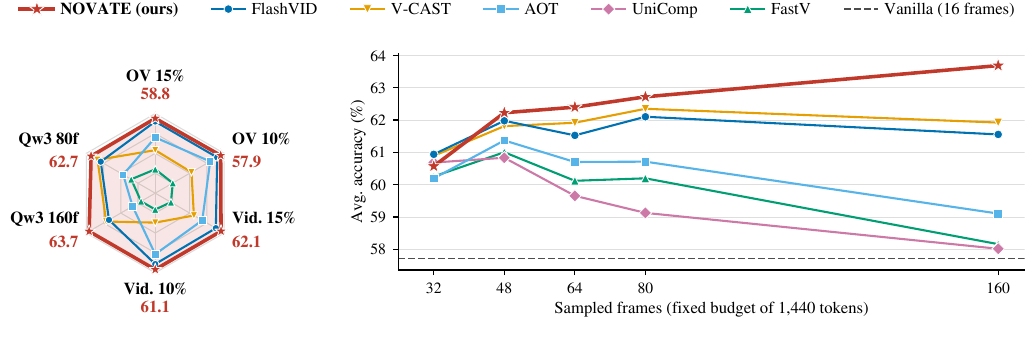}
  \caption{\textbf{Left}: average accuracy at low keep rates, from Table~\ref{tab:main} (LLaVA) and Table~\ref{tab:q3frames} (Qwen3-VL). OV and Vid.\ are LLaVA-OneVision and LLaVA-Video at the given keep rate, and Qw3 160f/80f is Qwen3-VL at $160$/$80$ frames. Each axis is rescaled independently, the numbers give the scores of NOVATE, and the legend applies to both panels.
  \textbf{Right}: average accuracy over VideoMME, MLVU and LongVideoBench on Qwen3-VL-8B with the visual-token budget fixed to that of the uncompressed model at $16$ frames ($1{,}440$ tokens). The $32$--$160$ frames correspond to $50$--$10\%$ keep rates, and the dashed line is the uncompressed model at $16$ frames.}
  \label{fig:results}
\end{figure*}

\paragraph{Comparisons with State-of-the-Art Methods.}
As shown in Table~\ref{tab:main}, we compare NOVATE with
representative video token compressors at keep rates of $25\%$,
$20\%$, $15\%$, and $10\%$, with accuracy averaged across the four
benchmarks.
On both LLaVA backbones, NOVATE attains the highest average at $15\%$
and $10\%$.
At $10\%$ it reaches $57.9$ on LLaVA-OneVision and $61.1$ on LLaVA-Video,
which retains $98.1\%$ and $95.8\%$ of the uncompressed models.
These averages are $0.3$ and $0.5$ points above FlashVID.
As the keep rate drops from $25\%$ to $10\%$, NOVATE's mean score
drops by $1.4$ points on LLaVA-OneVision and $1.6$ on LLaVA-Video,
compared with $1.9$ and $2.3$ points for FlashVID, respectively.
Table~\ref{tab:main} also lists the recently proposed GleanVID~\cite{yang2026gleanvid} at the $25\%$ keep rate, the setting reported in its paper.
Fig.~\ref{fig:results} (left) collects the low keep-rate settings of Table~\ref{tab:main} and Table~\ref{tab:q3frames}, where NOVATE has the highest average on all three backbones.

\paragraph{Efficiency Analysis.}
\label{sec:efficiency}
As shown in Table~\ref{tab:efficiency_ov}, NOVATE reduces compression
time by $31.3\%$ and LLM forward time by $7.0\%$ relative to FlashVID.
Compared with the uncompressed LLaVA-OV-7B baseline, NOVATE achieves
a $5.1\times$ prefill speedup and a $1.9\times$ TTFT speedup, compared
with $4.2\times$ and $1.8\times$, respectively, for FlashVID.

\begin{table}[t]
\centering
\caption{Efficiency on LLaVA-OneVision-7B at $32$ frames and $10\%$ keep rate.
Times are milliseconds. Prefill is compression plus the LLM forward,
and TTFT adds vision encoding (about $398$\,ms for every method). $\Delta$ is the speedup over the uncompressed model.}
\label{tab:efficiency_ov}
\begingroup
\fontencoding{T1}\fontsize{8}{9.4}\selectfont
\setlength{\tabcolsep}{1.5pt}
\setlength{\aboverulesep}{0pt}\setlength{\belowrulesep}{0pt}
\renewcommand{\arraystretch}{1.2}
\resizebox{\linewidth}{!}{%
\begin{tabular}{lcccccc}
\toprule[1.2pt]
\textbf{Method} & \textbf{Comp.$\downarrow$} & \textbf{LLM$\downarrow$} & \textbf{Prefill$\downarrow$} & \textbf{$\Delta\uparrow$} & \textbf{TTFT$\downarrow$} & \textbf{$\Delta\uparrow$} \\
\midrule
\gr{LLaVA-OV-7B} & \gr{--} & \gr{558.7} & \gr{558.7} & \gr{$1.0\times$} & \gr{957.0} & \gr{$1.0\times$} \\
+ FlashVID & 63.2 & 70.2 & 133.4 & $4.2\times$ & 529.7 & $1.8\times$ \\
\rowcolor{blue!12}
\textbf{+ NOVATE (ours)} & \textbf{43.4} & \textbf{65.3} & \textbf{108.7} & $\mathbf{5.1\times}$ & \textbf{507.0} & $\mathbf{1.9\times}$ \\
\bottomrule[1.2pt]
\end{tabular}}
\endgroup
\end{table}

Per-frame time and storage complexity are analyzed in the Appendix.
\begin{table*}[!t]
\centering
\caption{Qwen3-VL-8B with the visual-token budget fixed to that of the uncompressed model at $16$ frames ($1{,}440$ tokens).
Each column group samples more frames and compresses them to the same budget, and the percentage is the matching keep rate.
Vanilla at $16$ frames scores 60.0 (V-MME), 57.6 (MLVU), 55.5 (LVB) and 57.7 (Avg.).
\textbf{Bold} marks the best result in each column.}
\label{tab:q3frames}
\begingroup
\fontencoding{T1}\fontsize{8}{9.4}\selectfont
\setlength{\tabcolsep}{1.5pt}
\setlength{\aboverulesep}{0pt}\setlength{\belowrulesep}{0pt}
\renewcommand{\arraystretch}{1.2}
\resizebox{\textwidth}{!}{%
\begin{tabular}{l*{5}{cccc}}
\toprule[1.2pt]
\multirow{2}{*}{\textbf{Method}} & \multicolumn{4}{c}{\textbf{32 frames (50\%)}} & \multicolumn{4}{c}{\textbf{48 frames (33\%)}} & \multicolumn{4}{c}{\textbf{64 frames (25\%)}} & \multicolumn{4}{c}{\textbf{80 frames (20\%)}} & \multicolumn{4}{c}{\textbf{160 frames (10\%)}} \\
\cmidrule(lr){2-5}\cmidrule(lr){6-9}\cmidrule(lr){10-13}\cmidrule(lr){14-17}\cmidrule(lr){18-21}
& \textbf{V-MME} & \textbf{MLVU} & \textbf{LVB} & \textbf{Avg.$\uparrow$} & \textbf{V-MME} & \textbf{MLVU} & \textbf{LVB} & \textbf{Avg.$\uparrow$} & \textbf{V-MME} & \textbf{MLVU} & \textbf{LVB} & \textbf{Avg.$\uparrow$} & \textbf{V-MME} & \textbf{MLVU} & \textbf{LVB} & \textbf{Avg.$\uparrow$} & \textbf{V-MME} & \textbf{MLVU} & \textbf{LVB} & \textbf{Avg.$\uparrow$} \\
\midrule
FastV & 62.2 & 61.3 & 57.2 & 60.2 & 63.7 & 62.3 & 57.0 & 61.0 & 63.0 & 61.3 & 56.0 & 60.1 & 63.1 & 61.0 & 56.5 & 60.2 & 61.1 & 59.4 & 54.0 & 58.2 \\
UniComp & \textbf{63.4} & 61.0 & 57.7 & 60.7 & 63.3 & 61.8 & 57.4 & 60.8 & 62.4 & 60.9 & 55.6 & 59.6 & 62.3 & 60.6 & 54.5 & 59.1 & 61.9 & 60.0 & 52.2 & 58.0 \\
AOT & 62.5 & 61.6 & 56.5 & 60.2 & 63.6 & 63.0 & 57.5 & 61.4 & 62.8 & 63.2 & 56.1 & 60.7 & 63.9 & 61.4 & 56.8 & 60.7 & 60.5 & 64.0 & 52.8 & 59.1 \\
V-CAST & 62.8 & \textbf{62.4} & 57.4 & \textbf{60.9} & 63.7 & 62.8 & \textbf{58.9} & 61.8 & \textbf{63.3} & 64.4 & 58.0 & 61.9 & 64.0 & 64.4 & 58.6 & 62.3 & 63.1 & 65.0 & 57.6 & 61.9 \\
FlashVID & 63.0 & 62.0 & \textbf{57.8} & \textbf{60.9} & \textbf{64.3} & 62.9 & 58.7 & 62.0 & 63.1 & 63.8 & 57.7 & 61.5 & \textbf{64.1} & 64.0 & 58.2 & 62.1 & 63.4 & 66.1 & 55.2 & 61.6 \\
\rowcolor{blue!12}
\textbf{NOVATE} & 62.5 & 62.0 & 57.2 & 60.6 & 63.4 & \textbf{64.4} & \textbf{58.9} & \textbf{62.2} & \textbf{63.3} & \textbf{65.4} & \textbf{58.5} & \textbf{62.4} & 63.8 & \textbf{65.0} & \textbf{59.4} & \textbf{62.7} & \textbf{63.9} & \textbf{68.5} & \textbf{58.6} & \textbf{63.7} \\
\bottomrule[1.2pt]
\end{tabular}}
\endgroup
\end{table*}
\paragraph{More Frames under a Fixed Budget.}
\label{sec:frames}
Fixing the token budget to that of the uncompressed model at $16$ frames, we sample $32$ to $160$ frames on Qwen3-VL-8B~\cite{bai2025qwen3vl}, whose long context accommodates them, and compress each setting to the same budget. Fig.~\ref{fig:results} (right) and Table~\ref{tab:q3frames} report the three long-video benchmarks on their complete question sets.
Wider temporal coverage pays off: at $48$ frames every compressor already exceeds the $16$-frame average of $57.7$ by $3.1$ to $4.5$ points, and NOVATE gains the most, rising from $60.6$ at $32$ frames to $63.7$ at $160$ frames, against $60.9$ to $61.6$ for FlashVID.
From $48$ frames on NOVATE has the highest average, and at $160$ frames it leads the next best method, V-CAST, by $1.8$ points. Over FlashVID, its largest gains are on LongVideoBench ($58.6$ against $55.2$) and MLVU ($68.5$ against $66.1$).

\subsection{Ablation}
\label{sec:ablation}

Table~\ref{tab:ablation_module} ablates the LLaVA-Video NOVATE run of Table~\ref{tab:main}, with $64$ frames, $K{=}1024$ ($10\%$), the four benchmarks and official lmms-eval metrics, and Table~\ref{tab:ablation_q3} repeats it in the frame-scaling setting of Sec.~\ref{sec:frames}.
Each row changes one component and keeps the rest of NOVATE; w/o history disables history updates, and frame budgets differ between rows.
Rel.\ is the percentage of the uncompressed LLaVA-Video average.
\begin{figure*}[t]
  \centering
  \includegraphics[width=\textwidth]{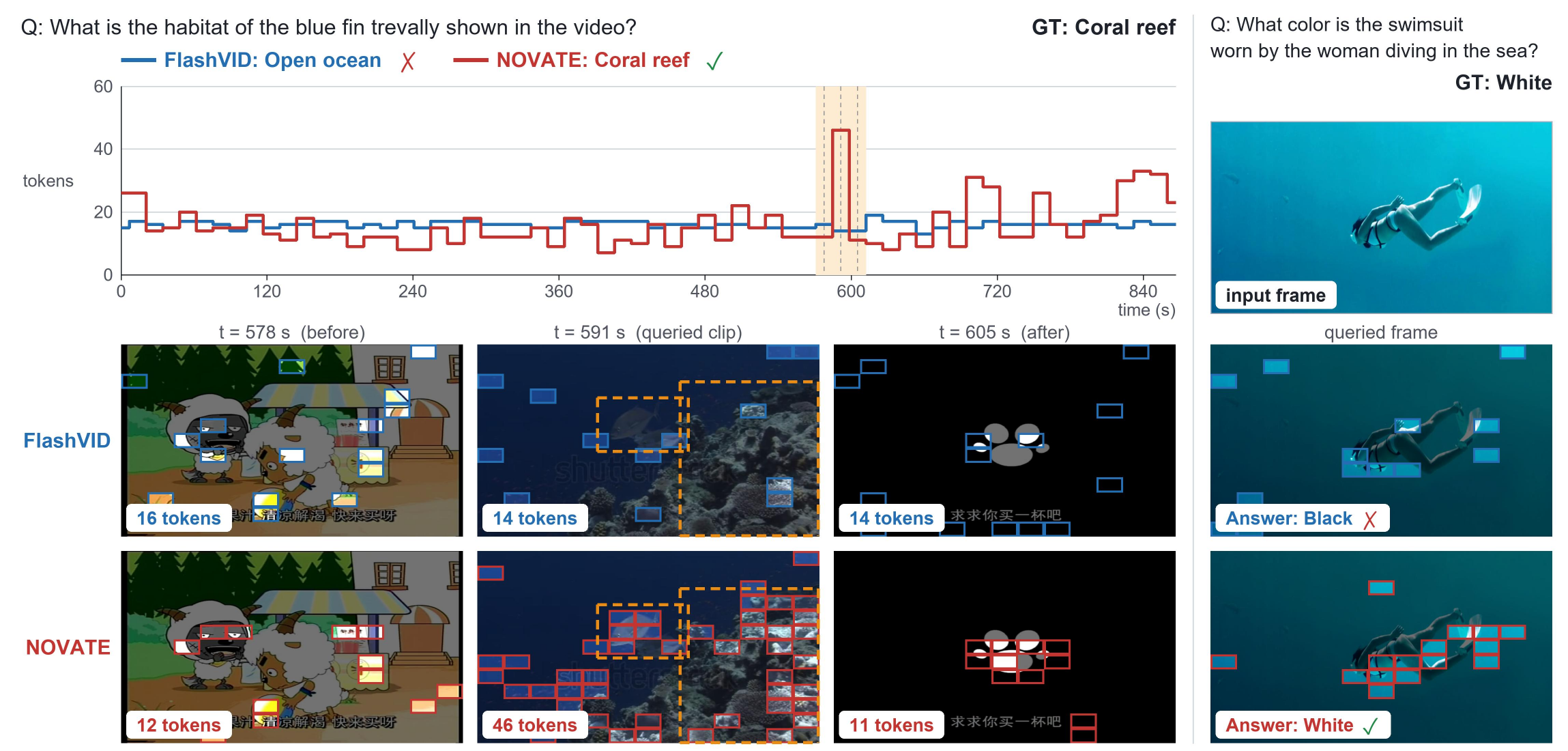}
  \caption{NOVATE vs.\ FlashVID on MLVU (LLaVA-Video-7B, $K{=}1024$).
\textbf{Left.} Frame budgets and retained tokens near the queried
frame. Dashed boxes mark answer evidence.
\textbf{Right.} Retained tokens in the queried frame.}

  \label{fig:visualization}
\end{figure*}
\paragraph{Effect of CFBA.}
w/o CFBA uses uniform frame budgets with DTS unchanged.
It costs $1.1$ points on MLVU and $1.0$ on LongVideoBench; VideoMME is unchanged and MVBench gains $0.3$.
On VideoMME, it gains $0.7$ points on short videos but loses $0.8$ on long ones, where uniform budgets spend tokens on static segments at the expense of brief events.
The short, slowly changing MVBench clips are already covered by uniform budgets.

\paragraph{Effect of DTS.}
w/o DTS keeps CFBA but retains the highest-attention tokens in each frame.
This causes the largest drop, $3.2$ points on MLVU and $2.3$ on LongVideoBench, since attention favors the same salient regions frame after frame and many kept tokens repeat earlier content.
On $100$ MLVU videos, removing DTS or history increases mean post-selection feature distortion $D_{\mathrm{post}}$ (Table~\ref{tab:ablation_module}); see the Appendix for its definition and limitations.
Measuring the energy within each frame instead (w/o history) lowers the average from $61.1$ to $60.7$ and MLVU by $1.3$ points.

\paragraph{Ablation under a tight per-frame budget.}
On Qwen3-VL-8B with $160$ frames and the budget from Sec.~\ref{sec:frames}
($9$ tokens per frame on average), all ablations lower the mean score
(Table~\ref{tab:ablation_q3}).
Removing DTS again causes the largest drop ($3.1$ points on average and
$5.0$ on LongVideoBench).
Uniform allocation and removing history cost $0.6$ and $0.5$ points on
average, respectively.
Disabling feedback ($g_t{=}1$), admitting all tokens to the candidate pool,
and dropping the local representativeness weight ($w_{t,i}{=}1$) reduce the
mean by $0.2$, $0.3$, and $0.4$ points, respectively, though the unrestricted
pool improves LongVideoBench by $1.2$ points.
On LLaVA-Video at a $10\%$ keep rate (about $16$ tokens per frame), these
three ablations change the mean by at most $0.2$ points, driven by LRS and pool rather than feedback (Appendix).

\begin{table}[t]
\centering
\caption{
NOVATE ablations on LLaVA-Video-7B at a $10\%$ keep rate
($K{=}1024$). Rel.\ reports mean accuracy as a percentage of the
uncompressed baseline. Accuracy is evaluated on the full benchmark
splits, while $D_{\mathrm{post}}$ is averaged over a shared set of
$100$ MLVU videos.
}
\label{tab:ablation_module}
\begingroup
\fontencoding{T1}\fontsize{8}{9.4}\selectfont
\setlength{\tabcolsep}{2.4pt}
\setlength{\aboverulesep}{0pt}\setlength{\belowrulesep}{0pt}
\renewcommand{\arraystretch}{1.2}
\hfuzz=0pt
\begin{tabular}{lcccccc}
\toprule[1.2pt]
\textbf{Method} & \textbf{V-MME$\uparrow$} & \textbf{MLVU$\uparrow$} & \textbf{LVB$\uparrow$} & \textbf{MVB$\uparrow$} & \textbf{Rel.$\uparrow$} & $\boldsymbol{D_{\mathrm{post}}\downarrow}$ \\
\midrule
\rowcolor{blue!12}
\textbf{NOVATE} & \textbf{60.4} & \textbf{68.2} & \textbf{56.4} & 59.4 & \textbf{95.8} & 0.0118 \\
w/o CFBA & \textbf{60.4} & 67.1 & 55.4 & \textbf{59.7} & 95.1 & \textbf{0.0117} \\
w/o DTS & 60.2 & 65.0 & 54.1 & 59.5 & 93.6 & 0.0155 \\
w/o history & 59.8 & 66.9 & \textbf{56.4} & \textbf{59.7} & 95.1 & 0.0126 \\
\bottomrule[1.2pt]
\end{tabular}
\endgroup
\end{table}

\begin{table}[t]
\centering
\caption{
Module ablation of NOVATE on Qwen3-VL-8B with $160$ frames and the
visual-token budget of Sec.~\ref{sec:frames} ($1{,}440$ tokens, $10\%$ keep rate).
Avg.\ is the three-benchmark mean.
}
\label{tab:ablation_q3}
\begingroup
\fontencoding{T1}\fontsize{8}{9.4}\selectfont
\setlength{\tabcolsep}{2.4pt}
\setlength{\aboverulesep}{0pt}\setlength{\belowrulesep}{0pt}
\renewcommand{\arraystretch}{1.2}
\hfuzz=0pt
\begin{tabular}{lcccc}
\toprule[1.2pt]
\textbf{Method} & \textbf{V-MME$\uparrow$} & \textbf{MLVU$\uparrow$} & \textbf{LVB$\uparrow$} & \textbf{Avg.$\uparrow$} \\
\midrule
\rowcolor{blue!12}
\textbf{NOVATE} & \textbf{63.9} & \textbf{68.5} & 58.6 & \textbf{63.7} \\
w/o CFBA & 63.6 & 67.7 & 57.9 & 63.1 \\
w/o feedback & 63.5 & 68.3 & 58.6 & 63.5 \\
w/o DTS & 61.6 & 66.6 & 53.6 & 60.6 \\
w/o history & 63.0 & 68.3 & 58.3 & 63.2 \\
w/o pool & 62.3 & 68.0 & \textbf{59.8} & 63.4 \\
w/o LRS & 63.5 & 68.0 & 58.3 & 63.3 \\
\bottomrule[1.2pt]
\end{tabular}
\endgroup
\end{table}

\subsection{Visualization}
\label{sec:visualization}

Fig.~\ref{fig:visualization} shows two MLVU questions that NOVATE
answers correctly and FlashVID misses. On the left, CFBA briefly
raises the budget for the queried reef frame in a long cartoon.
NOVATE retains the fish and reef and answers ``Coral reef,''
whereas FlashVID keeps mostly open-water tokens and answers
``Open ocean.'' On the right, at similar frame budgets, DTS
retains tokens on the diver's swimsuit, while FlashVID focuses
on the surrounding water and misses the color cue. These examples illustrate how CFBA adjusts frame budgets and DTS
selects tokens within frames, helping preserve the evidence needed.

\section{Conclusion}
\label{sec:conclusion}

We present NOVATE, a training-free framework for feature-distortion minimization under a fixed video token budget. CFBA directs tokens toward underrepresented frames, while DTS retains tokens with the highest omission cost. Both modules use the same unexplained energy measured against the
retained history. Selected tokens update the history,
feeding back into budget refinement and token selection for later frames. Under aggressive compression, NOVATE achieves the highest mean accuracy among the compared compressors on both LLaVA backbones at $15\%$ and $10\%$ keep rates, with a $5.1\times$ prefill speedup
on LLaVA-OneVision-7B at $10\%$.
NOVATE also improves accuracy by scaling to more frames at a fixed token
budget, leading the runner-up by $1.8$ points on Qwen3-VL-8B at
$160$ frames.

\bibliographystyle{refstyle}
\bibliography{main}

\clearpage
\renewcommand{\dbltopfraction}{0.95}\renewcommand{\dblfloatpagefraction}{0.4}\renewcommand{\textfraction}{0.05}\setcounter{dbltopnumber}{2}
\twocolumn[{\centering{\Large\bfseries Appendix}\par\vspace{1.2em}}]
\appendix

This appendix provides the full derivations, implementation and
evaluation details, and additional analyses that support Sections~3 and~4 of
the main paper:
\begin{itemize}
\item \textbf{Section~\ref{sec:app-grp-method}:} Method details and
  theoretical analysis, including the rate--distortion view of NOVATE, the
  initial budget plan, the exact-budget property and the conditional
  optimality of DTS (supporting Main Secs.~3.1--3.3).
\item \textbf{Section~\ref{sec:app-grp-setup}:} Implementation, computational
  cost, evaluation protocol and baseline reproduction (supporting Main
  Sec.~4.1).
\item \textbf{Section~\ref{sec:app-grp-results}:} Additional results, covering
  frame scaling, component ablations, the contribution of the closed loop,
  hyperparameter sensitivity, post-selection distortion and the paired
  comparison with GleanVID (supporting Main Secs.~4.2 and~4.3).
\item \textbf{Section~\ref{sec:app-visual}:} Visualizations of token selection
  and retained-set redundancy (supporting Main Sec.~4.4).
\item \textbf{Section~\ref{sec:app-grp-eff}:} Efficiency analysis, with
  end-to-end latency, Prefill across frame counts and the cost against
  GleanVID (supporting Main Sec.~4.2).
\item \textbf{Section~\ref{sec:app-design}:} Discussion of the design choices
  of CFBA and of sequential selection (supporting Main Secs.~3.2 and~3.3).
\end{itemize}
The code will be made publicly available.

\section{Method details and theoretical analysis}
\label{sec:app-grp-method}

\subsection{Scope and notation}

This appendix details NOVATE's constrained feature-distortion
formulation, Closed-loop Frame-level Budget Allocation (CFBA),
and Distortion-guided Token Selection (DTS).
For $T\ge2$ and frame $t\in\{0,\ldots,T-1\}$, let
$\mathbf x_{t,i}\in\mathbb R^d$ be an original visual feature
and $S_t$ its retained index set.
The input budget $K$ is an integer satisfying $0\le K\le TM$.
The output consists of exactly $K$ original tokens in their
original temporal and spatial order.
Token count serves as a rate proxy. The objective is a
computable feature-distortion surrogate inspired by
rate--distortion theory~\cite{shannon1959coding,sullivan1998rate}.

\subsection{Feature distortion conditioned on retained history}
\label{sec:app-distortion}

\paragraph{Context-debiased features.}
Let $\boldsymbol\mu_X$ be the mean over all $N=TM$ tokens of the
video. The implementation subtracts it from every token,
\begin{equation}
 \hat{\mathbf x}_{t,i}
 =\mathbf x_{t,i}-\boldsymbol\mu_X,
 \label{eq:app_debias}
\end{equation}
which removes the component shared by the whole video.
These features supply the scoring signals.
The language model receives the selected original
$\mathbf x_{t,i}$.

\paragraph{Historical least-squares error.}
Let $\mathbf B_{t-1}\in\mathbb R^{d\times r}$ contain orthonormal
directions from previously retained debiased features. Zeroed
storage columns are omitted from this notation.
For a candidate $\hat{\mathbf x}$, the least-squares problem is
\begin{equation}
 \min_{\mathbf a\in\mathbb R^r}
 \|\hat{\mathbf x}-\mathbf B_{t-1}\mathbf a\|_2^2.
 \label{eq:app_ls}
\end{equation}
Since $\mathbf B_{t-1}^\top\mathbf B_{t-1}=\mathbf I$,
the minimizer is $\mathbf a^*=\mathbf B_{t-1}^\top\hat{\mathbf x}$.
Substitution yields
\begin{equation}
 e_{t,i}=\|(\mathbf I-\mathbf B_{t-1}\mathbf B_{t-1}^\top)
 \hat{\mathbf x}_{t,i}\|_2^2.
 \label{eq:app_energy}
\end{equation}
For empty history, $e_{0,i}=\|\hat{\mathbf x}_{0,i}\|_2^2$.
Projection is used to estimate the cost of discarding content. It is not a reconstruction step performed by the language model.

\paragraph{Sequential omission objective.}
For positive local weights $w_{t,i}$, define
\begin{equation}
 D_t(S_t\mid\mathcal H_{t-1})
 =\sum_{i\notin S_t}w_{t,i}e_{t,i}.
 \label{eq:app_omission}
\end{equation}
The video objective sums these frame costs subject to
$\sum_t|S_t|=K$ and $S_t\subseteq\mathcal C_t(|S_t|)$,
where $\mathcal C_t$ is the candidate pool of the budget-coupled attention gate detailed below.
The sum includes every omitted spatial position, including
those outside the candidate pool.
The reference is the history available before the current frame. The objective is not the reconstruction error obtained by fitting
all frames to the final selected set.
Earlier selections affect later bases and budgets.
Consequently, exact frame-wise selection does not imply global
optimality of the selection sequence or an accuracy guarantee
for downstream video understanding.

\subsection{Rate--distortion view of NOVATE}
\label{sec:app-rd}

\begin{figure*}[!t]
\centering
\includegraphics[width=\textwidth]{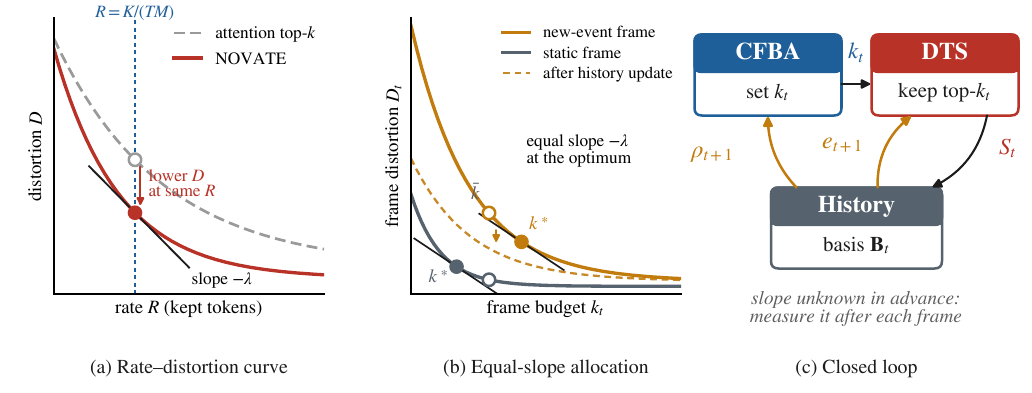}
\caption{Rate--distortion view of NOVATE.
(a) Operational rate--distortion curve (schematic). Rate is the kept-token
count (labelled $R$ in the panel), which the main paper normalizes to
$R=K/(TM)$. Distortion is the total omission cost, i.e., the weighted
unexplained energy of the discarded tokens. At the budget shown, the
operating point of a convex, continuous curve is where a line of slope
$-\lambda$ touches it, so it minimizes $D+\lambda R$. The post-selection
diagnostic of Table~\ref{tab:app-proxy} is consistent with a lower $D$ at
the same rate than attention top-$k$ selection.
(b) Allocation across frames (idealized). For independent frames with
convex distortion, optimal budgets $k^\ast$ give every frame the same slope
$-\lambda$, so a frame with a new event receives more tokens than a static
frame, while uniform budgets $\bar k$ do not. Once earlier tokens
enter the history, the curve of a frame moves down (dashed), so its slope is
known only after the preceding frames are selected.
(c) The kept tokens $S_t$ update the history $\mathbf B_t$, which then serves
both modules for the next frame. CFBA corrects the plan with the unexplained
fraction $\rho_{t+1}$, and DTS ranks tokens by their weighted residual
$w_{t+1,i}e_{t+1,i}$. Curves in (a) and (b) are schematic.}
\label{fig:app-rd}
\end{figure*}

The main paper motivates the method by analogy to image and video coding,
where rate--distortion optimization decides how many bits each coding
unit receives and which coding mode it uses under a limited bit
budget~\cite{shannon1959coding,sullivan1998rate}. NOVATE faces the same
two decisions for visual tokens, how many tokens each frame keeps and
which tokens they are. Eq.~(3) of the main paper states them as one
operational rate--distortion problem at a fixed token rate, and
Table~\ref{tab:app-rd} and Fig.~\ref{fig:app-rd} make the
correspondence explicit. The two decisions are dependent because the
retained tokens determine the history against which later omission costs
are measured. The controller is a rate--distortion-motivated policy, not
an exact solution of the sequence-level objective. Exactness holds for
budget conservation and for DTS given the history, budget, candidate
pool and weights (Secs.~\ref{sec:app-cfba} and~\ref{sec:app-dts}).

\paragraph{Correspondence.}
Table~\ref{tab:app-rd} maps each element of operational rate--distortion
coding to its counterpart in NOVATE. The rate is the retained-token
count $K$, equivalently the fraction $R=K/(TM)$ of the main paper. The
distortion is the total omission cost $\sum_i w_{t,i}e_{t,i}$ over the
discarded tokens, the weighted form of the unexplained energy $e_{t,i}$
in Eq.~\ref{eq:app_energy}. The same residual energy underlies the
objective and the token score through $w_{t,i}e_{t,i}$, and the
frame-budget feedback through the unweighted ratio $\rho_t$ (main paper,
Eq.~(5)). In this proxy, content the history predicts exactly contributes
nothing when discarded (Fig.~\ref{fig:app-rd}a).

\begin{table}[h]
\centering
\small
\caption{Operational rate--distortion coding and its counterpart in
NOVATE (analogy).}
\label{tab:app-rd}
\setlength{\tabcolsep}{4pt}
\begin{tabular}{@{}ll@{}}
\toprule
Rate--distortion coding & NOVATE \\
\midrule
rate budget & token budget $K$ \\
coding unit & frame $t$ \\
bit allocation & frame budget $k_t$ (CFBA) \\
mode decision & retained set $S_t$ (DTS) \\
decoded reference & history basis $\mathbf B_{t-1}$ \\
distortion & omission cost $w_{t,i}e_{t,i}$ \\
rate control & feedback $\rho_t\rightarrow g_t$, $\sum_t k_t=K$ \\
\bottomrule
\end{tabular}
\end{table}

\paragraph{Threshold within a frame.}
Given the history, budget, candidate pool and weights, the per-frame
problem $\min_{S_t}D_t(S_t\mid\mathcal H_{t-1})$ with
$S_t\subseteq\mathcal C_t(k_t)$ and $|S_t|=k_t$ is solved exactly by
keeping the $k_t$ largest omission costs in the pool
(Sec.~\ref{sec:app-dts}). In Lagrangian form,
$\min_{S_t}D_t+\lambda_t|S_t|$ over $S_t\subseteq\mathcal C_t(k_t)$, a
token is kept when its omission cost exceeds $\lambda_t$, and $\lambda_t$
lies between the $k_t$-th and the $(k_t{+}1)$-th largest in-pool cost.
DTS is therefore the exact intra-frame solution.

\paragraph{Dependent allocation across frames.}
With independent frames and diminishing marginal gain, optimal budgets
would equalize the marginal distortion reduction per token across
frames, so frames with more new content would receive more tokens
(Fig.~\ref{fig:app-rd}b). The initial plan of Sec.~\ref{sec:app-plan}
is a heuristic realization of this principle through temporal novelty. It is
not an optimality claim, because both the pool $\mathcal C_t(k_t)$ and the weights $w_{t,i}$
depend on $k_t$, so equal slopes are not necessary for Eq.~(3). In NOVATE later curves also move
down as the history grows, so a frame's realized marginal gain is known
only after earlier frames are selected. This dependent allocation is why
the main paper solves Eq.~(3) sequentially, and the resulting allocations
are compared by downstream accuracy rather than assumed optimal
(Table~\ref{tab:app-plansub}).

\paragraph{The closed loop as rate control.}
CFBA closes the loop as a codec rate controller does. The plan sets the
allocation, the coded output measures the residual each frame still
carries, and the correction moves rate toward the frames where that
residual is largest, under an exact total-rate constraint
(Fig.~\ref{fig:app-rd}c and Sec.~\ref{sec:app-cfba}).
Sec.~\ref{sec:app-loop} supports this reading. The ratio $\rho_t/\bar\rho_{t-1}$
tracks the frame's marginal gain (median Spearman $0.75$ within clips),
and the w/o-feedback ablation lowers the three LLaVA-OneVision
benchmarks by $0.4$--$0.8$ points (Table~\ref{tab:app-abl-ov}) while
changing LLaVA-Video and Qwen3-VL by at most $0.2$ points
(Sec.~\ref{sec:app-abl}), a small and backbone-dependent effect.

\subsection{Novelty-based initial budgets}
\label{sec:app-plan}

\paragraph{Local directional history.}
We average debiased features in a $2\!\times\!2$ neighborhood
at each position using stride $1$ and replicated bottom/right
boundaries.
Let $\mathbf u_{t,i}$ be the normalized local feature.
For $t\ge1$,
\begin{equation}
 \mathbf h_{t,i}
 =\operatorname{norm}\!\left(\sum_{\tau<t}\mathbf u_{\tau,i}\right),
 \qquad b_{t,i}=\mathbf h_{t,i}^\top\mathbf u_{t,i}.
 \label{eq:app_direction}
\end{equation}
This mean direction is a directional-statistics
reference~\cite{banerjee2005hypersphere}.
The history sum uses all preceding frames at a fixed grid position.
For a nonzero sum, it minimizes the sum of squared distances to
the previous unit directions over unit reference vectors.
Numerical normalization divides by the norm floored at $10^{-8}$.

\paragraph{Calibrated novelty.}
Using the baseline and squared fluctuation scale available
before frame $t$, we compute
\begin{equation}
 \kappa_{t,i}
 =\frac{[\mu_{t-1,i}-b_{t,i}]_+}
 {\sqrt{\max(v_{t-1,i},0)+10^{-8}}}.
 \label{eq:app_kappa}
\end{equation}
After scoring, the updates are
\begin{equation}
 \begin{aligned}
 \mu_{t,i}&=0.9\mu_{t-1,i}+0.1b_{t,i},\\
 v_{t,i}&=0.9v_{t-1,i}+0.1(b_{t,i}-\mu_{t,i})^2.
 \end{aligned}
 \label{eq:app_novelty_ema}
\end{equation}
The initial states are $\mu_{0,i}=v_{0,i}=1$.
For $T\ge2$, frame $0$ copies frame $1$'s score.
The denominator is a running fluctuation scale computed with
the updated mean, not an unbiased variance estimate.
The novelty score measures downward departures from historical
alignment in local fluctuation units.

\paragraph{Initial capacity distribution.}
Let $\nu_t=\sum_i\kappa_{t,i}$ and
$p_t=\nu_t/\sum_\tau\nu_\tau$. If the total is at most $10^{-12}$,
use $p_t=1/T$.
With ascending order statistics $\nu_{(j)}$, the Gini coefficient is
\begin{equation}
 G(\boldsymbol\nu)
 =\frac{2\sum_{j=1}^{T}j\nu_{(j)}}{T\sum_t\nu_t}
 -\frac{T+1}{T}.
 \label{eq:app_gini}
\end{equation}
It is clipped to $[0,1]$ and set to zero for vanishing total mass.
The continuous initial quota is
\begin{equation}
 \widetilde k_t^0
 =K\left(\frac{\alpha}{T}+(1-\alpha)p_t\right),
 \qquad \alpha=0.6-0.4G(\boldsymbol\nu).
 \label{eq:app_initial}
\end{equation}
We floor and cap the quotas, then distribute unassigned slots
according to fractional remainders among frames with available
capacity. The resulting integer plan satisfies
$\sum_t k_t^0=K$ and $0\le k_t^0\le M$.
This initializes CFBA. The feedback below determines the actual
frame budgets.

\subsection{Closed-loop feedback and budget conservation}
\label{sec:app-cfba}

\paragraph{Feedback statistic.}
Before current-frame selection, compute
\begin{equation}
 \rho_t=\frac{\sum_{i=1}^{M}e_{t,i}}
 {\max(\sum_{i=1}^{M}\|\hat{\mathbf x}_{t,i}\|_2^2,\delta)},
 \qquad\delta=10^{-12}.
 \label{eq:app_feedback}
\end{equation}
Both sums cover the whole frame.
Thus the attention gate does not change the feedback statistic.
Local weights are used for selection, not for this energy ratio.

Frame $0$ is excluded from the running reference because it has
an empty retained history.
Frame $1$ initializes $\bar\rho_1=\rho_1$. For $t\ge2$,
$\bar\rho_t=0.5\bar\rho_{t-1}+0.5\rho_t$.
When the preceding reference is positive, the correction is
\begin{equation}
 g_t=\operatorname{clip}_{[0.5,2]}
 \left[\left(\rho_t/\bar\rho_{t-1}\right)^\beta\right].
 \label{eq:app_correction}
\end{equation}
Otherwise $g_t=1$.
The correction is computed before updating the reference, so the
first two frames use unit corrections.
The default is $\beta=1$. Setting $\beta=0$ disables the controller
and uses the initial integer plan directly.

\paragraph{Remaining-budget allocation.}
Initialize $K_0^{\rm rem}=K$.
For $t<T-1$, define $A_t=\sum_{\tau>t}k_\tau^0$ and compute
\begin{equation}
 \widetilde k_t=\operatorname{round}\!\left(
 \frac{K_t^{\rm rem}g_t k_t^0}
 {\max(g_t k_t^0+A_t,\delta)}\right).
 \label{eq:app_quota}
\end{equation}
Rounding follows the implementation's nearest-integer convention
with ties to even.
Apply
\begin{equation}
 \begin{aligned}
 L_t&=\max\bigl(0,K_t^{\rm rem}-M(T-t-1)\bigr),\\
 U_t&=\min(M,K_t^{\rm rem}),\\
 k_t&=\operatorname{clip}_{[L_t,U_t]}(\widetilde k_t),\qquad
 K_{t+1}^{\rm rem}=K_t^{\rm rem}-k_t.
 \end{aligned}
 \label{eq:app_feasible}
\end{equation}
Set $k_{T-1}=K_{T-1}^{\rm rem}$.
The future initial weights remain fixed. Their realized shares
change as the remaining budget is consumed.

\paragraph{Exact-budget property.}
Suppose $0\le K_t^{\rm rem}\le M(T-t)$.
The upper bound $k_t\le\min(M,K_t^{\rm rem})$ gives
$K_{t+1}^{\rm rem}\ge0$ and a feasible current quota.
The lower bound gives
\begin{equation}
 K_{t+1}^{\rm rem}=K_t^{\rm rem}-k_t\le M(T-t-1).
\end{equation}
The invariant therefore holds at the next frame.
It starts from the valid input budget $K\le TM$, and implies
$0\le K_{T-1}^{\rm rem}\le M$ at the last frame.
Assigning that remainder exhausts the budget exactly:
$\sum_t k_t=K$.
This property concerns token counts and capacity constraints. The feedback rule is a sequential allocation policy for the
feature-distortion objective.

\subsection{Local weights and exact conditional token selection}
\label{sec:app-dts}

\paragraph{Budget-coupled attention gate.}
For $k_t>0$, let $\mathcal C_t$ contain the attention top
$n_t=\min(M,3k_t)$ positions.
Attention affects eligibility, while the score inside the pool
is determined by weighted feature distortion.

\paragraph{Local representativeness.}
Using original features, let $\mathbf p_{t,i}^{\rm loc}$ be the
local $2\!\times\!2$ mean and $\bar{\mathbf x}_t$ the frame mean.
Define
\begin{equation}
 \begin{aligned}
 \Delta_{t,i}&=\cos(\mathbf x_{t,i},\mathbf p_{t,i}^{\rm loc})
 -\cos(\mathbf x_{t,i},\bar{\mathbf x}_t),\\
 \ell_{t,i}&=\log(1+\exp(4\Delta_{t,i}))/4.
 \end{aligned}
 \label{eq:app_local}
\end{equation}
Let $\ell_t^{\min}$ and $\ell_t^{\max}$ be the extrema
\emph{within the candidate pool}. For every frame position, set
\begin{equation}
 \begin{aligned}
 z_{t,i}&=\operatorname{clip}_{[0,1]}\!\left(
 \frac{\ell_{t,i}-\ell_t^{\min}}
 {\max(\ell_t^{\max}-\ell_t^{\min},\delta)}\right),\\
 w_{t,i}&=1+\lambda z_{t,i},\qquad\lambda=1.
 \end{aligned}
 \label{eq:app_weight}
\end{equation}
If the scores are constant in a nonempty pool, all in-pool weights
equal one. Weights outside the pool still follow Eq.~\ref{eq:app_weight}.
For $k_t=0$, selection and the basis update are skipped. We define
$w_{t,i}=1$ for all frame positions in this empty-pool case, extending
the omission objective without evaluating pool extrema.

\paragraph{Conditional optimality of top-$k_t$.}
Fix the pre-frame history, $k_t$, the candidate pool and its
normalization. Then $s_i=w_{t,i}e_{t,i}$ is fixed and nonnegative.
For any feasible $S\subseteq\mathcal C_t$ with $|S|=k_t$,
\begin{equation}
 D_t(S\mid\mathcal H_{t-1})
 =\sum_{i\in\mathcal F_t}s_i-\sum_{i\in S}s_i.
 \label{eq:app_decompose}
\end{equation}
The first sum is constant. Hence the top-$k_t$ scores maximize
the second sum and minimize the omission cost exactly.
An exchange of a selected lower score with an excluded higher
score reduces the cost, proving the claim.
The omitted costs outside $\mathcal C_t$ are also constant in
this conditional problem.
Across different budgets, the candidate pool and normalization
can change. Across frames, the history changes.
This argument establishes the fixed-state result only.

\subsection{History update and complete procedure}

For selected features, form the matrix of new directions
\begin{equation}
 \mathbf R_t=(\mathbf I-\mathbf B_{t-1}\mathbf B_{t-1}^\top)
 [\hat{\mathbf x}_{t,i}]_{i\in S_t}.
 \label{eq:app_new_directions}
\end{equation}
The implementation computes a reduced QR decomposition
$\mathbf R_t=\mathbf Q_t\mathbf U_t$.
Column $j$ of $\mathbf Q_t$ is retained when
\begin{equation}
 |(\mathbf U_t)_{jj}|>
 10^{-4}\max_l|(\mathbf U_t)_{ll}|.
 \label{eq:app_qr_threshold}
\end{equation}
Other columns are zeroed in the stored matrix. They contribute
nothing to projection.
The new columns are appended to the existing basis.
The basis is carried over the whole video without segment resets.
The numerical threshold suppresses weak new directions, so the
stored basis is a numerical approximation to the selected span.

The complete procedure ties the per-frame steps together. Algorithm~\ref{alg:app-full} summarizes it.

\begin{algorithm}[t]
\caption{NOVATE: full procedure}
\label{alg:app-full}
\begin{algorithmic}[1]
\Require video features $\mathbf X$, budget $K$, initial plan $\{k_t^0\}$
\Ensure selected sets $\{S_t\}_{t=0}^{T-1}$, basis $\mathbf B_{T-1}$
\State compute $\hat{\mathbf X}$ by Eq.~\ref{eq:app_debias}
\State $\mathbf B_{-1}\gets\emptyset$, $K_0^{\rm rem}\gets K$, $\bar\rho$ unset
\For{$t=0,\ldots,T-1$}
 \State $(k_t,e_t,K_{t+1}^{\rm rem},\bar\rho_t)\gets$
 CFBA$(t,T,\hat{\mathbf X}_t,\mathbf B_{t-1},\{k_t^0\},K_t^{\rm rem},\bar\rho_{t-1})$
 \Comment{CFBA, main paper}
 \If{$k_t>0$}
  \State $(S_t,\mathbf B_t)\gets$
  DTS$(\mathbf X_t,\hat{\mathbf X}_t,a_t,k_t,e_t,\mathbf B_{t-1})$
  \Comment{DTS, main paper}
 \Else
  \State $S_t\gets\emptyset$, $\mathbf B_t\gets\mathbf B_{t-1}$
 \EndIf
\EndFor
\State \textbf{assert} $|\bigcup_{t=0}^{T-1}S_t|=K$
\State \Return $\{S_t\}_{t=0}^{T-1}$, $\mathbf B_{T-1}$
\end{algorithmic}
\end{algorithm}

The basis is fixed throughout each frame's selection.
The algorithm does not recompute the scores after selecting
individual tokens within that frame.
Full-video centering and initial budget normalization occur
before this sequential pass.

\section{Implementation and experimental settings}
\label{sec:app-grp-setup}

\subsection{Implementation and computational cost}

The default configuration is $r=3$, $\beta=\lambda=1$, feedback clip
$[0.5,2]$, feedback EMA $0.5$, local temperature $\tau=4$,
Gini mapping $\alpha=0.6-0.4G(\boldsymbol\nu)$ and novelty damping
$\gamma=0.9$. The same values are used for every backbone, benchmark and
compression ratio. Numerical guards for normalization, QR and denominators use fixed constants (e.g.\ $\delta=10^{-12}$) shared by all runs. The LLaVA-Video reference implementation uses
a $13\!\times\!13$ spatial grid, and local pooling follows the backbone's
visual grid.

With $N=TM$, context debiasing (Eq.~\ref{eq:app_debias}) subtracts the
video mean and costs $O(Nd)$.
Novelty scores compare each frame with the frames before it, which
costs $O(T^2Md)$ for $T$ frames.
If $q_{t-1}$ basis columns are stored before frame $t$, projecting
its features costs $O(Mdq_{t-1})$.
The selected-feature QR costs $O(dk_t^2)$ when $k_t\le d$,
in addition to projection and ranking.
The stored history has at most $K$ columns, with $O(dK)$ storage. The full feature tensor requires
$O(Nd)$ storage.
Budget feedback adds scalar aggregation and quota updates, while
the projections, orthogonalization and preprocessing account for
the main selection work.
Language-model prefill time and compressor overhead are distinct
quantities and should be measured separately.
\subsection{Experimental details}

\paragraph{Post-selection feature distortion.}
For the LLaVA-Video-7B module ablation, we reuse cached visual features
and attention scores of MLVU videos ($64$ frames, $169$ tokens per frame) and
keep $K{=}1024$ tokens per video. Table~4 of the main paper uses a fixed
$100$-clip subset. Sec.~\ref{sec:app-proxy} repeats the measurement on all
$2{,}174$ MLVU questions.
We reproduce NOVATE, w/o CFBA,
w/o DTS and w/o history with the same selection procedure, run on CPU. For
w/o history the diagnostic still fits a basis to its final kept tokens, as for
every other variant.
For the final kept set
$S$, let $\mathbf B_S$ be an orthonormal basis of its context-debiased
features. We compute
\begin{equation}
 D_{\mathrm{post}}(S)=
 \frac{\sum_{t,i}\|\hat{\mathbf x}_{t,i}
 -\mathbf B_S\mathbf B_S^{\top}\hat{\mathbf x}_{t,i}\|_2^2}
 {\sum_{t,i}\|\hat{\mathbf x}_{t,i}\|_2^2},
 \label{eq:app_post_distortion}
\end{equation}
and report its arithmetic mean over the $100$ videos. The basis is
computed by QR decomposition with a relative rank threshold.
Unlike the sequential omission objective, this diagnostic projects all
video tokens onto the final kept subspace and uses no local weights.
The means are $0.0118$ for NOVATE, $0.0117$ for w/o CFBA, $0.0155$
for w/o DTS and $0.0126$ for w/o history. The direction is consistent on
every clip for w/o DTS and w/o history.
Accuracy in the main-paper ablation table is evaluated on the full
benchmarks, rather than this $100$-video subset.

\paragraph{Evaluation protocol.}
All accuracy numbers are produced with \textit{lmms-eval} under greedy
decoding ($16$ new tokens, $32$ for LongVideoBench) and FlashAttention-2.
LLaVA-OneVision-7B uses $32$ frames ($6{,}272$ visual tokens), LLaVA-Video-7B
$64$ frames ($10{,}816$ visual tokens), and Qwen3-VL-8B follows the frame-scaling protocol of Sec.~\ref{sec:q3frames} ($32$--$160$ frames at a fixed $1{,}440$-token budget). Re-run baselines use their official
repositories and released hyperparameters.

\paragraph{Realized token budgets.}
Methods do not all realize the nominal keep rate. AOT is threshold-based
and is configured to match the absolute token budget of the other re-runs. At the nominal $20\%$ setting its threshold saturates, which is why no
$20\%$ AOT row is reported. On LLaVA-Video the four nominal bands realize
$2{,}688$, $2{,}112$, $1{,}600$ and $1{,}024$ visual tokens ($24.9\%$,
$19.5\%$, $14.8\%$ and $9.47\%$ of $10{,}816$). On LLaVA-OneVision the
$10\%$ band realizes $608$ of $6{,}272$ ($9.69\%$).
\paragraph{Efficiency measurement.}
The efficiency table of the main paper reports, for LLaVA-OneVision-7B with
$32$ frames ($6{,}272$ visual tokens before compression), the compressor time
(\textit{Comp.}, i.e.\ token selection) and the language-model forward, with
$\textit{Prefill}=\textit{Comp.}+\textit{LLM}$. Times are per-question means
over the full VideoMME set, and the speedup is the uncompressed prefill time
divided by the compressed prefill. Vision encoding
is included only in TTFT, and autoregressive decoding is outside both columns.
A complementary end-to-end measurement that includes the whole call,
selection and decoding, is reported in Sec.~\ref{sec:app-latency}.

\subsection{Reproduction details}
\label{sec:repro}

\paragraph{Environments.}
LLaVA runs use A100-80GB GPUs with PyTorch 2.x and FlashAttention-2.
Qwen3-VL-8B runs use an A800-80GB GPU with the released FlashVID Qwen3-VL code and the same evaluation stack.

\paragraph{Datasets and preprocessing.}
All benchmarks are read from local copies of their public releases
through the \textit{lmms-eval} task definitions. Subtitles are off.
VideoMME ($2{,}700$ questions), MLVU dev ($2{,}174$, official M-Avg)
and LongVideoBench validation ($1{,}337$) use the unmodified
\textit{lmms-eval} prompt, answer-extraction and aggregation
functions. Our task configurations differ only in the dataset location and a
path remapping for LongVideoBench. MVBench ($4{,}000$ questions) uses
the \textit{lmms-eval} prompts and scorer. For the five tasks with start/end annotations (the three STAR tasks, action
localization and episodic reasoning), frames are sampled from the full video.
Every method receives the same frames.

\paragraph{Baseline settings.}
FastVID uses $c{=}8$, $d{=}0.4$, $p{=}4$, $\alpha{=}0.6$, with $\tau{=}0.9$ as in its LLaVA release. FlashVID uses $\alpha{=}0.7$, $T_\tau{=}0.8$, $f_e{=}1.25$, $K{=}20$ and inner-LLM
retention $0.3$. V-CAST uses budget temperature $0.7$, and AOT the anchor ratios of its release.
Each re-run executes the official repository inside our evaluation pipeline with the frames, visual
budget, frame-separator tokens, prompts and scorers of the main paper. The official FastV code
supports only LLaVA-1.5. On Qwen3-VL we use the FastV implementation released with FlashVID
unchanged, and on LLaVA-OneVision and LLaVA-Video we apply the same pruning rule to the LLaVA
language model. The last token's attention at layer $2$, averaged over heads, ranks the visual tokens,
all visual tokens are kept in the first $2$ LLM layers, and only the top-ranked ones within the budget
are passed to the later layers (after layer $3$ on Qwen3-VL, Sec.~\ref{sec:q3frames}).
All methods use $16$ new tokens ($32$ for LongVideoBench).

\paragraph{Evaluation setting.}
All methods in a column, including the uncompressed model, use the same
decoding, preprocessing and evaluation stack. LLaVA-Video keeps the official
grid layout, and Qwen3-VL-8B follows the frame-scaling protocol of Sec.~\ref{sec:q3frames}.
Comparisons are therefore within a column, and Rel.\ normalizes each method
by the uncompressed model of that column.

\paragraph{Baselines.}
Table~\ref{tab:repro} lists the code behind every re-run row.
Hyperparameters are those of each release (listed under Baseline settings above).
\begin{table}[h]
\centering
\caption{Source of each baseline.}
\label{tab:repro}
\small
\setlength{\tabcolsep}{3pt}
\begin{tabular}{@{}p{0.17\linewidth}p{0.77\linewidth}@{}}
\toprule
Method & Code and environment \\
\midrule
Vanilla & Official LLaVA and Qwen model code, no compression. \\
FastVID & Official repository, released LLaVA and Qwen code. \\
V-CAST & Official repository. On Qwen3-VL, tokens are compressed before the LLM, at the same position as FlashVID. \\
AOT & Official repository, inserted at the same position as V-CAST. \\
FastV & The official code supports only LLaVA-1.5. Qwen3-VL uses the FastV implementation released with FlashVID, and LLaVA applies the same rule. Pruning after layer $2$ ($3$ on Qwen3-VL). \\
FlashVID & Official repository. In the main table, the VideoMME and LongVideoBench entries are taken from the FlashVID paper, and MLVU and MVBench are re-run in our evaluation pipeline. The frame-scaling study re-runs its released Qwen3-VL code. \\
\bottomrule
\end{tabular}
\end{table}

\paragraph{Changes to third-party code.}
Third-party implementations are modified only to connect them to our
evaluation pipeline and data paths. Their token-compression algorithms are
unchanged.

\section{Additional experimental results}
\label{sec:app-grp-results}

\subsection{Provenance of the main-table numbers}
\label{sec:app-provenance}

Every NOVATE cell of the main table was traced back to a stored
\textit{lmms-eval} output file. Two conventions are relevant when
re-deriving the table:
(i) the MLVU figure is the macro average over the seven task types and the
MVBench figure the macro average over the 20 subtasks, while VideoMME and
LongVideoBench are micro accuracies. (ii) The reported Avg.\ column averages the four \emph{rounded} per-benchmark
values, and Rel.\ divides that average by the uncompressed baseline
($59.0$ for LLaVA-OneVision, $63.8$ for LLaVA-Video).

\subsection{Frame scaling under a fixed token budget}
\label{sec:q3frames}
\begin{figure*}[!t]
\centering
\includegraphics[width=\textwidth]{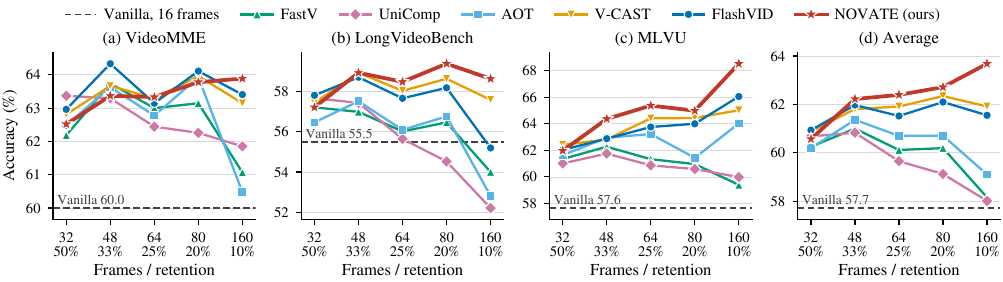}
\caption{Qwen3-VL-8B with the visual-token budget fixed to Vanilla at $16$ frames ($1{,}440$ tokens).
$32$--$160$ frames correspond to $50$--$10\%$ keep rates. The dashed line is Vanilla at $16$ frames. The vertical axes are cropped to the data range.}
\label{fig:q3frames}
\end{figure*}

Following the frame-scaling protocol of FlashVID~\cite{fan2026flashvid}, we fix the visual-token budget
of Qwen3-VL-8B to that of the uncompressed model at $16$ frames ($1{,}440$ tokens) and sample more frames,
compressing to the matching keep rate: $32$, $48$, $64$, $80$ and $160$ frames at $50$, $33.3$, $25$,
$20$ and $10\%$. All runs use the complete VideoMME ($2{,}700$), LongVideoBench ($1{,}337$) and MLVU
($2{,}174$) question sets and the official \textit{lmms-eval} aggregators (Table~3 of the main paper,
Fig.~\ref{fig:q3frames}). Every cell covers the complete question set.

\paragraph{Setup.} Frames are decoded and sampled with the Qwen3-VL loader
used by FlashVID, at a fixed per-frame pixel budget and without resizing. Every method receives the same sampled frames. Greedy decoding uses $16$ new
tokens ($32$ for LongVideoBench) on an A800-80GB GPU with the released
FlashVID Qwen3-VL code. FlashVID uses its released settings. FastV keeps
all visual tokens in the first $3$ LLM layers and prunes them after layer $3$,
since Qwen3-VL injects DeepStack features into the earlier layers. AOT,
V-CAST, UniComp and NOVATE compress the visual tokens before they enter the
LLM, at the same position as in the LLaVA experiments. UniComp uses the default
settings of its release, and NOVATE the defaults of the main experiments.

\paragraph{Budgets.} AOT, V-CAST, UniComp and NOVATE pass on average $1{,}166$--$1{,}440$ visual tokens to the
LLM. FlashVID passes about $1{,}800$, since its budget is averaged over layers (expansion $1.25$ before
layer $28$). FastV passes all visual tokens of the sampled frames to the first $3$ layers and prunes to
the budget afterwards. Budgets are therefore matched as each method defines them, not by the number of
tokens entering the LLM.

\paragraph{Observations.} Under the same budget, sampling more frames helps every method: at $48$
frames all of them exceed the $16$-frame Vanilla average ($57.7$) by $3.1$--$4.5$ points. FlashVID and
V-CAST stay at $61.5$ or above from $48$ to $160$ frames, whereas FastV, AOT and UniComp fall back to $58.0$--$59.1$
at $160$ frames ($10\%$), mainly on LongVideoBench. NOVATE gains the most from additional frames. Its
average rises from $60.6$ at $32$ frames to $63.7$ at $160$ frames, and among the methods of
Fig.~\ref{fig:q3frames} it has the highest average from $48$ frames on, $1.8$ points above V-CAST at $160$
frames. At $32$ frames it is $0.3$ points below FlashVID. GleanVID is compared on the same protocol, together
with its cost, in Table~\ref{tab:app-gleanvid-q3}.

\subsection{Component ablation across budgets and backbones}
\label{sec:app-abl}

We ablate NOVATE on the three backbones, in the order of the main table,
under the evaluation protocol of the main table. On Qwen3-VL-8B we ablate
every module in the frame-scaling setting of Sec.~\ref{sec:q3frames}.

\begin{table}[h]
\centering
\small
\caption{Feedback ablation on LLaVA-OneVision-7B ($32$ frames, $10\%$ keep).}
\label{tab:app-abl-ov}
\setlength{\tabcolsep}{6pt}
\begin{tabular}{@{}lccc@{}}
\toprule
Method & V-MME & MLVU & LVB \\
\midrule
\textbf{NOVATE} & $56.7$ & $62.8$ & $55.2$ \\
w/o feedback & $56.3$ \scriptsize{($-0.4$)} & $62.0$ \scriptsize{($-0.8$)} & $54.7$ \scriptsize{($-0.5$)} \\
\bottomrule
\end{tabular}
\end{table}

\paragraph{Component ablation results.}
On LLaVA-OneVision (Table~\ref{tab:app-abl-ov}), removing the feedback
lowers VideoMME, MLVU and LongVideoBench by $0.4$, $0.8$ and $0.5$ points.

\paragraph{Ablation on Qwen3-VL-8B.}
In the frame-scaling setting with $160$ frames ($10\%$ keep), each frame
receives the fewest tokens of the three backbones.
Table~\ref{tab:ablation_q3} reports the complete VideoMME,
LongVideoBench and MLVU sets.
Removing any module lowers the average.
DTS has the largest effect, since attention-only selection loses $3.1$ points and
$5.0$ on LongVideoBench.
Uniform budgets change the average by $0.6$. Removing only the feedback
changes it by $0.2$, within run-to-run noise.
Without the retained history, the average changes by $0.5$ points.
This supports measuring the distortion against what has already been
kept rather than within each frame.
The attention gate and the local representativeness weight add $0.3$
and $0.4$ points.
Sec.~\ref{sec:app-loop} separates the use of the history in DTS and in CFBA.

\paragraph{Replacing the initial plan.}
We replace the temporal-novelty plan $k_t^0$ by three other allocations,
uniform, Dirichlet random and the curvature allocation of V-CAST, while keeping
all other components of NOVATE unchanged (LLaVA-Video, $64$ frames, $K=1024$,
all $2{,}174$ MLVU questions). Every replacement lowers MLVU, by $0.94$ to
$2.07$ points (Table~\ref{tab:app-plansub}).

\begin{table}[h]
\centering
\small
\caption{Replacing the initial plan of NOVATE (MLVU, LLaVA-Video, $K=1024$).
All other components are unchanged. $\Delta$ is relative to NOVATE.}
\label{tab:app-plansub}
\setlength{\tabcolsep}{4pt}
\begin{tabular}{@{}lcc@{}}
\toprule
Initial plan & MLVU & $\Delta$ \\
\midrule
\textbf{Temporal novelty (NOVATE)} & $68.19$ & $0.00$ \\
Uniform & $67.25$ & $-0.94$ \\
Dirichlet random & $66.12$ & $-2.07$ \\
Curvature (V-CAST) & $67.09$ & $-1.10$ \\
\bottomrule
\end{tabular}
\end{table}

\paragraph{VideoMME by duration.}
The main text quotes a short/long split for w/o CFBA. On the same LLaVA-Video
$10\%$ setting, w/o CFBA
minus NOVATE is $+0.7$ on short clips ($73.6$ against $72.9$), $+0.3$ on medium
($59.4$ against $59.1$) and $-0.8$ on long clips ($48.3$ against $49.1$). The
differences are computed per question and agree with the main-text numbers.

\subsection{What the closed loop contributes}
\label{sec:app-loop}
After each frame, the tokens NOVATE keeps enter the retained history
$\mathbf{B}_t$. The history then reaches later frames in two places
(main paper, Secs.~3.2 and 3.3):
\begin{itemize}
\item \textbf{History in selection (DTS).} The unexplained
  energy $e_{t+1,i}$ of every token of the next frame is measured against
  the history, and DTS ranks tokens by it, so content that is already
  retained is not selected again.
\item \textbf{History in budget allocation (CFBA).} The unexplained
  fraction $\rho_{t+1}$ is measured against the same history and rescales
  the frame's budget through $g_{t+1}$.
\end{itemize}
w/o feedback fixes $g_t=1$ and removes the history from CFBA only. w/o
history keeps the basis empty, so $\rho\equiv1$ and the history is removed
from both. The remaining method
is the same per-frame selector with the same open-loop plan, which is the
``selector plus static adaptive allocation'' alternative to a closed loop.
Replacing CFBA by uniform budgets removes both the adaptive plan and the
feedback. These ablations answer different questions. History-conditioned
selection itself has precedents, and the added budget-feedback path makes the
allocation depend on the tokens actually retained rather than on a
predetermined plan alone. We test the two uses separately.

\paragraph{History in selection (DTS).}
Sec.~\ref{sec:app-redund} measures how much of the retained set repeats
content kept in earlier frames, over all $10{,}211$ questions of the four
benchmarks (LLaVA-Video, $K=1024$). Without the history, $50.3\%$ of the
retained tokens are near-duplicates (cosine $>0.9$) of earlier retained
tokens, against $18.4\%$ for NOVATE, and NOVATE is lower on $10{,}207$ of the
$10{,}211$ questions. Attention-only selection behaves the same way
($44.4\%$). Replacing the plan by uniform budgets while keeping the history
changes the rate only slightly ($21.5\%$). Removing re-selected content is
therefore a property of conditioning on the history, which a static
allocation does not provide. Because DTS ranks tokens by their residual with
respect to the history, a low duplicate rate is partly what the selector is
built to produce. We read it as a check that history-conditioned selection
operates and of its size. In accuracy, removing the history lowers the average on both backbones,
from $61.1$ to $60.7$ on LLaVA-Video (four benchmarks, $10\%$ keep,
stratified bootstrap $p=0.22$) and from $63.7$ to $63.2$ on Qwen3-VL-8B
(three benchmarks, $160$ frames, $p=0.18$, with $217$ against $186$ discordant
questions). Neither drop is significant on its own, but the two agree in sign.

\paragraph{History in budget allocation (CFBA).}
The w/o feedback rows of Tables~\ref{tab:ablation_q3}
and~\ref{tab:app-abl-ov} remove the history from CFBA. The signal that drives the
correction tracks the quantity it should. Within each clip, the ratio
$\rho_t/\bar\rho_{t-1}$ and the marginal gain of the frame at its planned
budget, both normalized by the same running average, have a median Spearman
correlation of $0.75$, above $0.3$ on $2{,}132$ of the $2{,}174$ MLVU
questions. The correction costs about $10\%$ of the selection stage, or about
$1.2\%$ of end-to-end latency (Sec.~\ref{sec:app-latency}).

\paragraph{Selection changes across budgets.}
The two ablation settings of the main paper differ in both backbone and
per-frame budget (Qwen3-VL, $\approx 9$ tokens per frame, LLaVA-Video, $16$).
To vary only the budget we measure, on one backbone (LLaVA-Video, all
$2{,}174$ MLVU questions), how much of the selected set each switch changes as
the budget shrinks (Table~\ref{tab:app-swap}). The fraction changed by
removing LRS or the pool gate grows as the budget tightens, while the feedback
term stays at $12.2$--$13.9\%$.

\begin{table}[h]
\centering
\small
\caption{Fraction of selected tokens replaced when one component is switched
off (LLaVA-Video, all $2{,}174$ MLVU questions).}
\label{tab:app-swap}
\setlength{\tabcolsep}{4pt}
\resizebox{\columnwidth}{!}{%
\begin{tabular}{@{}lcccc@{}}
\toprule
Budget & tokens/frame & w/o feedback & w/o LRS & w/o pool \\
\midrule
$K=1024$ & $16$ & $12.9\%$ & $8.4\%$  & $35.2\%$ \\
$K=512$  & $8$  & $13.9\%$ & $11.3\%$ & $53.5\%$ \\
$K=256$  & $4$  & $12.2\%$ & $14.3\%$ & $69.9\%$ \\
\bottomrule
\end{tabular}}
\end{table}

\subsection{Hyperparameter sensitivity}
\label{sec:app-hparam}

The main paper uses $r=3$, $\beta=\lambda=1$ and a feedback-ratio clip of
$[0.5,2]$. We vary one setting at a time ($\beta$ and $\lambda$ jointly) on MLVU ($2{,}174$ questions,
LLaVA-Video, $10\%$ keep). Table~\ref{tab:app-hparam} reports the results.

\begin{table}[h]
\centering
\small
\caption{Hyperparameter sensitivity on MLVU (LLaVA-Video, $10\%$ keep). Each
block varies one setting and keeps the others at the default. $\beta$ and
$\lambda$ are varied together. $\Delta$ is relative to the default ($68.2$).}
\label{tab:app-hparam}
\begin{tabular}{@{}lcc@{}}
\toprule
Configuration & MLVU & $\Delta$ \\
\midrule
\multicolumn{3}{l}{\textbf{Candidate-pool ratio} $r$} \\
$r=2$ & $67.4$ & $-0.8$ \\
\textbf{$\boldsymbol{r=3}$ (default)} & $68.2$ & $0.0$ \\
$r=4$ & $68.1$ & $-0.1$ \\
$r=5$ & $67.9$ & $-0.3$ \\
\midrule
\multicolumn{3}{l}{\textbf{$\beta$ and $\lambda$} (varied jointly)} \\
$0.5$ & $67.7$ & $-0.5$ \\
\textbf{$\mathbf{1}$ (default)} & $68.2$ & $0.0$ \\
$2$ & $68.2$ & $0.0$ \\
\midrule
\multicolumn{3}{l}{\textbf{Feedback clip}} \\
\textbf{$\mathbf{[0.5,2]}$ (default)} & $68.2$ & $0.0$ \\
$[0.25,4]$ & $67.8$ & $-0.4$ \\
\bottomrule
\end{tabular}
\end{table}

\paragraph{Analysis.}
All seven configurations lie within $0.8$ points: $r=4$ is $0.1$ below
$r=3$, doubling $\beta$ and $\lambda$ leaves the score unchanged after
rounding, and widening the feedback clip by a factor of two changes it by
$0.4$. The largest change is $r=2$ ($-0.8$): a smaller candidate pool starts
to exclude tokens that the selection stage keeps.
No configuration in Table~\ref{tab:app-hparam} exceeds the default after rounding. These are single runs
without error bars. Differences below roughly $0.5$ points are within
run-to-run variation.

\paragraph{LRS weight alone.}
Table~\ref{tab:app-hparam} varies $\beta$ and $\lambda$ together. To isolate
$\lambda$, we fix $\beta=1$ and $r=3$ and sweep $\lambda$ on VideoMME
($2{,}700$ questions) and LongVideoBench ($1{,}337$ questions), again with
LLaVA-Video at $10\%$ keep (Table~\ref{tab:app-lambda}).

\begin{table}[h]
\centering
\small
\caption{Sensitivity to the LRS weight $\lambda$ (LLaVA-Video, $10\%$ keep,
$\beta=1$, $r=3$).}
\label{tab:app-lambda}
\begin{tabular}{@{}lcc@{}}
\toprule
$\lambda$ & VideoMME & LongVideoBench \\
\midrule
$0.5$ & $60.2$ & $56.8$ \\
\textbf{$\mathbf{1}$ (default)} & $60.4$ & $56.4$ \\
$2$ & $60.3$ & $56.5$ \\
\bottomrule
\end{tabular}
\end{table}

Over a fourfold range of $\lambda$, VideoMME moves by at most $0.2$ points and
LongVideoBench by at most $0.4$, both within run-to-run variation.

\subsection{Post-selection distortion on the full feature cache}
\label{sec:app-proxy}

The main paper motivates the objective with a
feature-space distortion diagnostic. We report it here for all MLVU questions
rather than a subset.

\paragraph{Definition and protocol.}
We use $D_{\mathrm{post}}$ of Eq.~\ref{eq:app_post_distortion} on all
$2{,}174$ MLVU questions, $64$ frames at $169$ tokens per frame with $K=1024$.

\begin{table}[h]
\centering
\small
\caption{Post-selection distortion $D_{\mathrm{post}}$ over all $2{,}174$ MLVU
questions (lower is better). ``NOVATE lower'' counts questions on which NOVATE
has the lower value than the ablated variant.}
\label{tab:app-proxy}
\resizebox{\columnwidth}{!}{%
\begin{tabular}{@{}lccc@{}}
\toprule
Variant & mean $D_{\mathrm{post}}$ & $\Delta$ vs.\ NOVATE & NOVATE lower \\
\midrule
\textbf{NOVATE}           & $0.01106$ & \multicolumn{2}{c}{reference} \\
w/o CFBA        & $0.01111$ & $+0.00005$ & $921/2{,}174$ \\
w/o DTS         & $0.01457$ & $+0.00352$ & $2{,}174/2{,}174$ \\
w/o history     & $0.01204$ & $+0.00098$ & $2{,}162/2{,}174$ \\
\bottomrule
\end{tabular}}
\end{table}

\paragraph{Result.}
Removing DTS raises $D_{\mathrm{post}}$ on every question, and removing the
history update raises it on $2{,}162$ of the $2{,}174$. Removing DTS has the largest effect
($+0.00352$). Uniform budgets (w/o CFBA) leave $D_{\mathrm{post}}$ nearly
unchanged ($+0.00005$) while costing $1.1$ MLVU points in the main-paper
ablation. $D_{\mathrm{post}}$ is a global feature diagnostic, whereas CFBA
acts on how the budget is spread across frames, so the diagnostic verifies
the selection mechanism and the accuracy effect of the allocation is
measured by the ablation.

\begin{figure*}[!t]
\centering
\includegraphics[width=\textwidth]{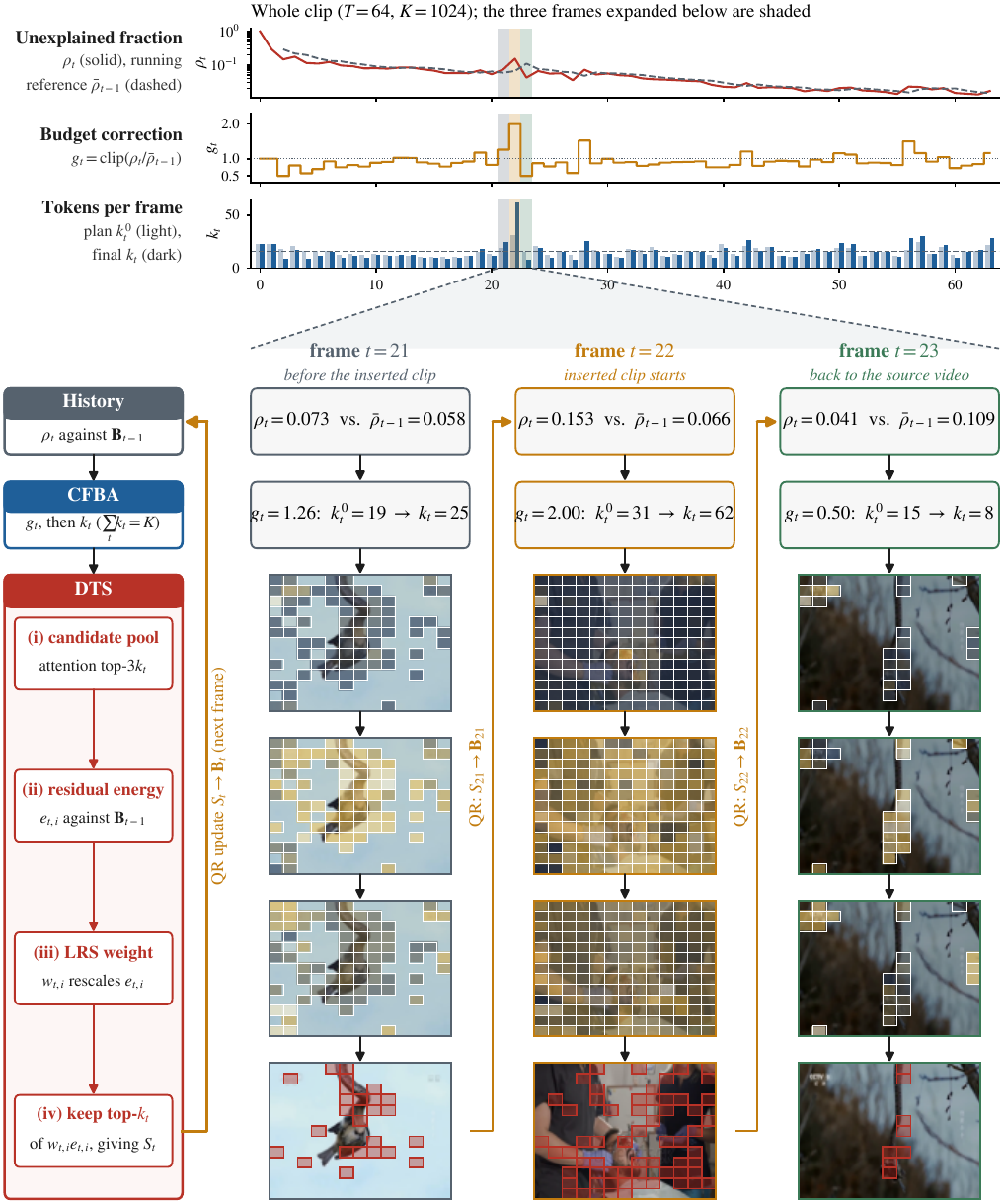}
\caption{Step-by-step trace of NOVATE on an MLVU needle clip
(LLaVA-Video-7B, $T{=}64$, $K{=}1024$). \textbf{Top.} Whole clip. The three
shaded frames are expanded below. \textbf{Bottom.} Each column is one frame
passing through the pipeline on the left. Brighter cells have larger values.
At $t{=}22$ the pool covers the whole frame since $3k_t>169$. Orange arrows:
kept tokens enter the history of the next frame.}
\label{fig:app-trace}
\end{figure*}

\subsection{Paired significance analysis}
\label{sec:app-paired}

\paragraph{Motivation.}
The margins over FlashVID are small ($0.3$ and $0.5$ points at $10\%$ keep
rate). We therefore report paired tests against GleanVID,
for which we have a reproduction in the same evaluation pipeline: these tests show where
a difference is resolvable and where it is not.

\paragraph{Protocol.}
Every question is paired across methods by a hash of its exact prompt
(question text plus decoded frame set), so that sharding differences between
runs cannot affect the pairing. Both methods are scored with the official
metric of each benchmark: VideoMME overall accuracy, MLVU as the macro average
over its seven task types, LongVideoBench as micro accuracy over its 1{,}337
questions, and MVBench as the macro average over its 20 subtasks. We use a
stratified bootstrap (1{,}000 resamples, resampling within task type and
subtask so that the macro structure is preserved) only for the minimum
detectable effect discussed below. Individual comparisons use the exact
McNemar test on the discordant pairs.

\paragraph{Rounding convention.}
All accuracy values in this appendix are reported to one decimal place, and
every aggregate --- the Avg.\ column and every difference $\Delta$ --- is
computed from the rounded per-benchmark values, matching the convention of
the main table.

\paragraph{Results.}
Against our reproduction of GleanVID (Sec.~\ref{sec:app-gleanvid}), the per-benchmark picture is:

\begin{itemize}
\item \textbf{MLVU: NOVATE improves all eight settings}
  ($+0.2$ to $+1.7$, sign test $p=0.004$), with two settings individually
  significant ($+1.5$, $p=0.030$ and $+1.7$, $p=0.022$, both on
  LLaVA-Video at $14.8\%$ and $10\%$).
\item \textbf{VideoMME, LongVideoBench and MVBench: all deltas are within the
  minimum detectable effect} ($1.6$--$1.9$ points for VideoMME and MVBench, $2.4$--$2.7$ for LongVideoBench). The paired design does
  not resolve their sign.
\end{itemize}

\paragraph{MLVU gain across task types.}
Table~\ref{tab:app-mlvu-tasks} breaks the $10\%$ keep rate down by MLVU task
type. NOVATE improves the MLVU macro average on both backbones. The gain is
consistent on \emph{needle} ($+3.7$ and $+2.3$), which rewards retrieving a
specific detail from a long clip. On LLaVA-Video the largest gains are
\emph{order} ($+7.9$) and \emph{count} ($+3.4$). On LLaVA-OneVision, plotQA
and anomaly recognition also contribute. Because the official metric is the
macro average over the seven types, these gains aggregate across task types.

\begin{table*}[t]
\centering
\small
\caption{MLVU accuracy by task type at $10\%$ keep. The overall column is the official MLVU score. \textbf{Bold}: higher value per backbone and task.}
\label{tab:app-mlvu-tasks}
\begin{tabular}{@{}llcccccccc@{}}
\toprule
Backbone & Method & plotQA & ego & needle & topic & order & count & anomaly & overall \\
\midrule
\multirow{2}{*}{LLaVA-OneVision} & \textbf{NOVATE} & $\mathbf{66.0}$ & $\mathbf{64.5}$ & $\mathbf{72.5}$ & $\mathbf{86.4}$ & $44.5$ & $34.5$ & $\mathbf{71.0}$ & $\mathbf{62.8}$ \\
 & GleanVID & $64.4$ & $62.5$ & $68.8$ & $85.7$ & $\mathbf{44.9}$ & $\mathbf{35.4}$ & $69.5$ & $61.6$ \\
\midrule
\multirow{2}{*}{LLaVA-Video} & \textbf{NOVATE} & $71.4$ & $66.2$ & $\mathbf{79.2}$ & $85.3$ & $\mathbf{62.6}$ & $\mathbf{45.6}$ & $67.0$ & $\mathbf{68.2}$ \\
 & GleanVID & $\mathbf{72.4}$ & $66.2$ & $76.9$ & $\mathbf{86.4}$ & $54.7$ & $42.2$ & $\mathbf{68.0}$ & $66.5$ \\
\bottomrule
\end{tabular}
\end{table*}

\paragraph{Resolution of the comparison.}
The resolution of the comparison bounds how any delta is read. From the
bootstrap standard errors, the minimum effect detectable at $80\%$ power with a
two-sided test at $\alpha=0.05$ is $1.6$--$2.7$ accuracy points depending on the
benchmark (VideoMME $1.6$--$1.8$, MLVU $1.8$--$1.9$, MVBench $1.8$--$1.9$,
LongVideoBench $2.4$--$2.7$).
(i) Deltas of $0.0$--$1.2$ points, of the size that separates NOVATE from
GleanVID on VideoMME, LVB and MVBench, are \emph{below} the resolution of this
design.
(ii) The MLVU effect at the low keep rates on LLaVA-Video ($+1.5$, $+1.7$) is
close to the MDE and is individually significant. It is the only per-benchmark
effect this design resolves.
(iii) Elsewhere the design resolves only differences above the MDE. Resolving
smaller differences requires a larger question set than the benchmarks provide.
The main-text margins over FlashVID ($0.3$ and $0.5$ points) are
therefore ranking-level differences.

\subsection{Reproduction of GleanVID in the same evaluation pipeline}
\label{sec:app-gleanvid}

\paragraph{Purpose of the reproduction.}
No official GleanVID code is released, so
its main-table entry is a number copied from its paper. Since copied numbers
are not comparable across evaluation pipelines, we re-implement the method from the
paper and run it through the same evaluation stack as NOVATE.

\paragraph{Implementation.}
The re-implementation follows the appendix defaults: context debiasing,
non-overlapping $2\times2$ neighborhoods, temporal novelty over all
preceding frames, Gini-adaptive $\alpha$, LRS, per-frame min--max
normalization and a reduced-QR basis.

\paragraph{Validation on LLaVA-OneVision.}
On LLaVA-OneVision our reproduction lands within $0.6$ points of the published
row on every benchmark (Table~\ref{tab:app-gleanvid}), indicating that our
evaluation stack matches the one used in prior work.

\paragraph{Result on LLaVA-Video.}
On LLaVA-Video the same implementation reproduces VideoMME, LongVideoBench
and MVBench to within $0.8$ points. For MLVU it gives $68.5$. The published
MLVU number uses a different protocol, so Table~\ref{tab:app-gleanvid}
reports both the copied and the reproduced value.

\begin{table*}[t]
\centering
\small
\setlength{\tabcolsep}{4pt}
\caption{GleanVID in our evaluation pipeline (our reproduction) versus the values
copied from its paper.}
\label{tab:app-gleanvid}
\begin{tabular}{@{}llccccc@{}}
\toprule
Backbone & Source & V-MME & MLVU & LVB & MVB & Avg. \\
\midrule
\multirow{5}{*}{LLaVA-OneVision (32 frames)}
 & paper (25\%)        & $59.7$ & $63.0$ & $57.3$ & $57.1$ & $59.3$ \\
 & ours, 25\%          & $59.1$ & $62.8$ & $57.2$ & $57.4$ & $59.1$ \\
 & ours, 20\%          & $59.7$ & $63.4$ & $57.6$ & $57.6$ & $59.6$ \\
 & ours, 14.8\%        & $58.4$ & $62.2$ & $56.0$ & $58.3$ & $58.7$ \\
 & ours, 10\%          & $57.3$ & $61.6$ & $56.1$ & $57.4$ & $58.1$ \\
\midrule
\multirow{5}{*}{LLaVA-Video (64 frames)}
 & paper (25\%)        & $62.6$ & $60.5$ & $57.2$ & $59.6$ & $60.0$ \\
 & ours, 25\%          & $63.0$ & $68.5$ & $58.0$ & $60.2$ & $62.4$ \\
 & ours, 20\%          & $62.9$ & $68.2$ & $58.2$ & $59.8$ & $62.3$ \\
 & ours, 14.8\%        & $62.2$ & $67.3$ & $58.3$ & $59.9$ & $61.9$ \\
 & ours, 10\%          & $61.1$ & $66.5$ & $57.5$ & $59.4$ & $61.1$ \\
\bottomrule
\end{tabular}
\end{table*}

\section{Visualizations}
\label{sec:app-visual}
\begin{figure*}[!t]
\centering
\includegraphics[width=0.92\textwidth]{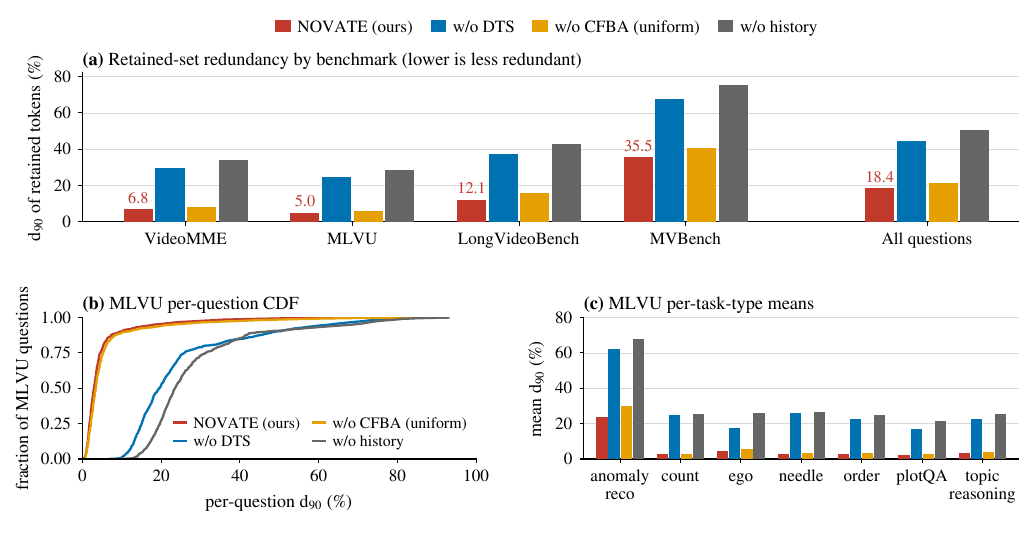}
\caption{Retained-set redundancy on LLaVA-Video-7B at $64$ frames and
$K{=}1024$ ($10\%$ keep), over all $10{,}211$ questions of the four main
benchmarks. $d_{90}$ is the mean fraction of retained tokens after frame
$0$ whose maximum cosine similarity to an earlier retained token exceeds
$0.9$ (context-debiased features). Lower is less redundant.
(a) Per-benchmark and overall means for the four variants.
95\% bootstrap intervals over questions are at most $\pm1.1$ points per
benchmark and $\pm0.4$ points overall, and are omitted because they are
smaller than the bars. The overall bar weights every question equally and
therefore differs from the mean of the four benchmark means. (b) Per-question cumulative
distribution on MLVU and (c) MLVU per-task-type means.
NOVATE is $18.4\%$, w/o DTS $44.4\%$, w/o CFBA (uniform) $21.5\%$ and
w/o history $50.3\%$, and the ordering is unchanged for
thresholds from $0.70$ to $0.95$.}
\label{fig:app-redund}
\end{figure*}

\begin{figure*}[!t]
\centering
\includegraphics[width=\textwidth]{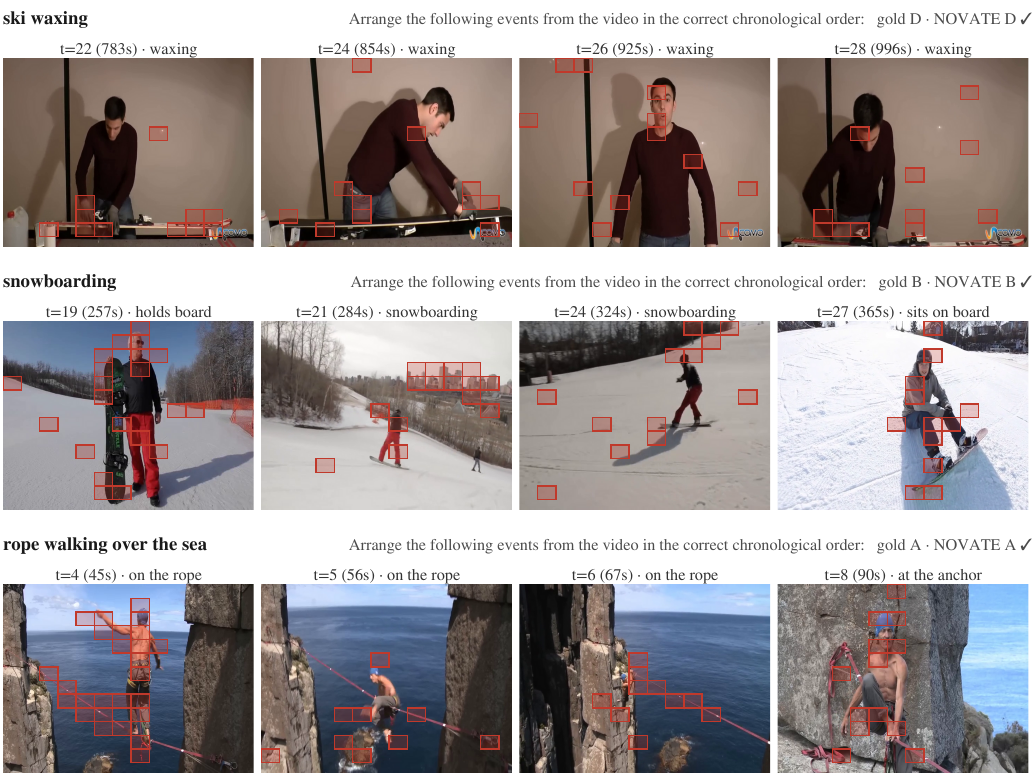}
\caption{Qualitative results of NOVATE on three MLVU order clips
(LLaVA-Video-7B, $64$ frames, $K{=}1024$). For each clip, four frames
containing the events named in the question with the retained
$13\times13$ cells outlined. The gold answer and NOVATE's logged
prediction are given above each clip.}
\label{fig:app-qual-a}
\end{figure*}

We visualize the two decisions NOVATE makes:
how many tokens each frame receives (CFBA) and which tokens fill that
budget (DTS). Sec.~\ref{sec:app-trace} traces both decisions step by step on one clip. The
qualitative results use three MLVU order clips, LLaVA-Video-7B, $64$ frames and
$K{=}1024$ ($10\%$ keep), the setting of the main-paper module ablation.
Masks are recomputed with the selector on the cached features of the
same run. On these clips the recomputed per-frame budgets reproduce
the minimum and maximum $k_t$ logged by that run. Frames are chosen as
the frames containing the events named in the question, by inspecting
the decoded clips independently of the masks, and the answers are taken
from the per-question logs. The figures illustrate what NOVATE keeps at
the queried events. The contribution of each module to accuracy is
reported in the main-paper ablation table and
Secs.~\ref{sec:app-abl} and~\ref{sec:app-proxy}.

\subsection{Step-by-step trace on one clip}
\label{sec:app-trace}

Fig.~\ref{fig:app-trace} follows one MLVU needle clip through NOVATE
(LLaVA-Video-7B, $64$ frames, $K{=}1024$). A clip of a dentist treating a
patient is inserted at $t{=}22$ into a wildlife documentary, and the question
asks about the dentist. Its tokens are new to the retained history, so
$g_{22}$ reaches the upper clip of $2$ and the frame receives $62$ tokens
instead of the planned $31$, spent on the dentist and the patient. Back in
the documentary at $t{=}23$, $g_{23}$ reaches the lower clip of $0.5$ and the
frame keeps $8$ tokens. All values are logged from the selector of the main
experiments.

\subsection{Qualitative results}

Each case shows four frames containing the events named in the question,
with the retained cells of the $13\times13$ grid outlined
(Fig.~\ref{fig:app-qual-a}).
Within a frame DTS keeps a token when the
retained history cannot explain its debiased feature, so the cells
concentrate on the object being manipulated and the moving person
(the ski and the waxing tools, the snowboarder and the rope walker), and few
cells are spent on static background already represented in earlier
frames. In all three clips NOVATE answers the order question correctly.
Fig.~4 of the main paper compares NOVATE with FlashVID on the same kind
of display.

\subsection{Retained-set redundancy}

\label{sec:app-redund}

\paragraph{Metric.}
For every retained token in frames $t\ge1$ we compute the maximum cosine
similarity to any token retained in an earlier frame. The comparison uses
the context-debiased features of Eq.~\ref{eq:app_debias}. Let $d_{90}$ be
the fraction of these tokens whose maximum similarity exceeds $0.9$, that
is, the fraction already represented, at that cosine, by content kept
earlier. The fraction is computed per question and
then averaged over all $10{,}211$ questions of the four benchmarks of the
main table (VideoMME $2{,}700$, MLVU $2{,}174$, LongVideoBench $1{,}337$,
MVBench $4{,}000$), with LLaVA-Video-7B at $64$ frames and $K{=}1024$
($10\%$ keep). Tokens retained in frame $0$ have no earlier retained token
and are excluded. All four variants run the selector on the same
cached features: NOVATE, w/o DTS, w/o CFBA and w/o history.

\paragraph{Result.}
$d_{90}$ is $18.4\%$ for NOVATE, $44.4\%$ for w/o DTS, $21.5\%$ for
w/o CFBA and $50.3\%$ for w/o history. The differences hold across
questions rather than being driven by a few clips, and a bootstrap over questions puts
the $95\%$ interval of $d_{90}$ at most at $\pm1.1$ points per benchmark
and $\pm0.4$ points overall, so they are not sampling noise. The ordering
is unchanged for thresholds from $0.70$ to $0.95$. The two variants
that drop the history-conditioned score (w/o DTS and w/o history)
re-select content that the retained set already spans.
Fig.~\ref{fig:app-redund} reports the values with the per-benchmark
breakdown.

\section{Efficiency analysis}
\label{sec:app-grp-eff}

\subsection{Measured end-to-end latency}
\label{sec:app-latency}

\paragraph{Relation to the main-text measurement.}
The efficiency table of the main paper reports Prefill and TTFT on
LLaVA-OneVision. Here we measure full-call end-to-end latency, decoding
included, on LLaVA-Video at three keep rates. Vision encoding and decoding are
shared by every method and do not shrink with the token budget, so the
end-to-end speedups ($1.59$--$1.90\times$) are smaller than the $5.1\times$
Prefill and $1.9\times$ TTFT reductions of the main paper.

\paragraph{Protocol.}
A single A100-80GB, batch size $1$, greedy decoding, one method per process.
We use a fixed MVBench subset: the first five questions are warmup and the
remaining $50$ are timed with CUDA events. Frame decoding is excluded
because it is common to every method. Each method is measured in three
independent process repetitions, and we report medians.

\paragraph{Load calibration.}
The GPU is otherwise idle. Every measurement block is anchored by the
uncompressed baseline, and blocks whose anchor deviates by more than a few
percent from the others are discarded. The retained blocks agree within
$1\%$ on the anchor.

\begin{table*}[t]
\centering
\small
\setlength{\tabcolsep}{4pt}
\caption{End-to-end latency on LLaVA-Video-7B (64 frames). ``Seq.'' is the
length of the sequence actually passed to the LLM, in tokens. It counts the
visual tokens, the row-separator tokens of LLaVA-Video and the text tokens,
so it exceeds the visual-token budget. Vanilla has no
selection stage, hence $0$\,ms and a $0\%$ share.}
\label{tab:app-latency}
\begin{tabular}{@{}llccccc@{}}
\toprule
Keep & Method & Latency (s) & TTFT (s) & Selection (ms) & Share & Seq. \\
\midrule
\multirow{5}{*}{25\%}
 & Vanilla  & $1.803$ & $1.783$ & $0$ & $0\%$ & $11{,}177$ \\
 & FastVID  & $1.069$ & $1.019$ & $42.4$  & $4.0\%$  & $3{,}412$ \\
 & FlashVID & $1.084$ & $1.063$ & $78.0$  & $7.2\%$  & $3{,}542$ \\
 & GleanVID & $1.357$ & $1.330$ & $349.3$ & $25.7\%$ & $3{,}483$ \\
 & \textbf{NOVATE} & $1.135$ & $1.115$ & $133.5$ & $11.8\%$ & $3{,}478$ \\
\midrule
\multirow{5}{*}{14.8\%}
 & Vanilla  & $1.822$ & $1.784$ & $0$ & $0\%$ & $11{,}177$ \\
 & FastVID  & $0.946$ & $0.902$ & $36.7$  & $3.9\%$  & $2{,}214$ \\
 & FlashVID & $0.986$ & $0.959$ & $77.7$  & $7.9\%$  & $2{,}366$ \\
 & GleanVID & $1.225$ & $1.204$ & $329.8$ & $26.9\%$ & $2{,}303$ \\
 & \textbf{NOVATE} & $1.049$ & $0.999$ & $121.7$ & $11.6\%$ & $2{,}292$ \\
\midrule
\multirow{5}{*}{10\%}
 & Vanilla  & $1.811$ & $1.781$ & $0$ & $0\%$ & $11{,}177$ \\
 & FastVID  & $0.920$ & $0.887$ & $56.1$  & $6.1\%$  & $1{,}610$ \\
 & FlashVID & $0.923$ & $0.900$ & $79.4$  & $8.6\%$  & $1{,}681$ \\
 & GleanVID & $1.212$ & $1.163$ & $351.3$ & $29.0\%$ & $1{,}616$ \\
 & \textbf{NOVATE} & $0.955$ & $0.909$ & $100.5$ & $10.5\%$ & $1{,}610$ \\
\bottomrule
\end{tabular}
\end{table*}

\paragraph{Latency results.}
NOVATE is $1.59$--$1.90\times$ faster than the uncompressed model and
$14$--$22\%$ faster than GleanVID. The selection stage accounts for
$10.5$--$11.8\%$ of end-to-end time, against $25.7$--$29.0\%$ for GleanVID. This is the method-specific cost, while vision encoding and decoding are
shared by every method.

\paragraph{Where the selection time goes.}
Instrumenting the selection stage at $25\%$ keep shows that about half of it
is spent on the per-frame residual projection
against the growing orthogonal basis, $22.2$--$23.7\%$ on the QR update itself,
$15.4$--$16.5\%$ on the local-representativeness weights, and
$9.5$--$11.1\%$ on budget planning. The bottleneck is therefore not the QR
factorisation but the projection against a basis that grows to the full
budget, which has complexity $O(TMd\,q)$ with the basis rank $q$ growing to the keep budget.
The residual projection therefore dominates. Incremental or blocked
updates are the natural systems extension.

\paragraph{Second backbone: Qwen3-VL-8B at $160$ frames.}
We repeat the measurement in the frame-scaling setting of the main paper
(Qwen3-VL-8B, $160$ frames compressed to the $1{,}440$-token budget, $10\%$
keep) on a fixed set of $200$ VideoMME questions. One A800-80GB GPU, batch
size $1$, greedy decoding with one new token, so the reported times are
time to first token. Every method recomputes vision encoding. Stages are
timed with CUDA synchronization, and Prefill is compression plus the LLM
forward as in the main efficiency table. Method order rotates per question,
the first five questions are warmup, and Table~\ref{tab:app-latency-q3}
reports medians over the remaining $195$.

The GPU is otherwise idle, and the medians are stable across repetitions.
\begin{table}[h]
\centering
\small
\caption{Latency on Qwen3-VL-8B at $160$ frames and $10\%$ keep (ms, median
over $195$ VideoMME questions). ``Tok.'' is the number of visual tokens passed
to the LLM. FlashVID additionally prunes inside the LLM. Vanilla at $16$
frames has the same visual-token budget and is listed for reference. It has no
compressor, hence $0$\,ms in the Comp.\ column. \textbf{Bold}: lowest value among the compressors.}
\label{tab:app-latency-q3}
\setlength{\tabcolsep}{3pt}
\begin{tabular}{@{}lrrrrr@{}}
\toprule
Method & Comp. & LLM & Prefill & TTFT & Tok. \\
\midrule
Vanilla, $16$ fr. & $0$ & $158$ & $158$ & $216$ & $1{,}440$ \\
Vanilla, $160$ fr. & $0$ & $1{,}629$ & $1{,}630$ & $2{,}146$ & $13{,}733$ \\
\midrule
FlashVID & $143$ & $255$ & $396$ & $913$ & $1{,}786$ \\
V-CAST & $219$ & $242$ & $460$ & $977$ & $1{,}372$ \\
GleanVID & $715$ & $242$ & $958$ & $1{,}475$ & $1{,}372$ \\
\textbf{NOVATE} & $\mathbf{127}$ & $242$ & $\mathbf{369}$ & $\mathbf{887}$ & $1{,}372$ \\
\bottomrule
\end{tabular}
\end{table}

\paragraph{Results.}
On this backbone NOVATE has the lowest compression time, Prefill and TTFT of
the compared compressors. Against the uncompressed model at $160$ frames it
reduces Prefill by $4.4\times$ and TTFT by $2.4\times$. NOVATE is faster than
GleanVID and V-CAST on nearly every question and faster than FlashVID in
Prefill on most questions ($75/97$ in the measurement of Sec.~\ref{sec:app-latency-frames}), with the same direction in every quarter of the
question set. FlashVID's compression time varies much more than that of the
other methods under the same conditions because its tree merging is
content-dependent.

\begin{figure}[!hb]
\centering
\includegraphics[width=\columnwidth]{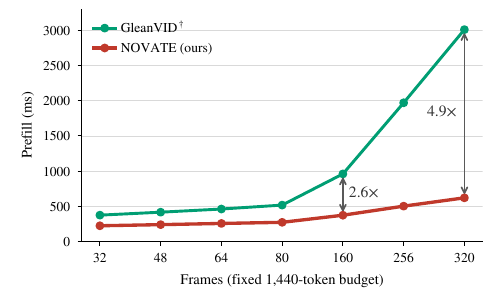}
\caption{Prefill of NOVATE and GleanVID$^\dagger$ on Qwen3-VL-8B under the
frame-scaling protocol (median over $97$ VideoMME questions, values of
Table~\ref{tab:app-gleanvid-q3}). Arrows mark the ratio at $160$ and $320$
frames. $^\dagger$Our re-implementation (no official code).}
\label{fig:app-prefill-glean}
\end{figure}

\begin{figure*}[!t]
\centering
\includegraphics[width=0.92\textwidth]{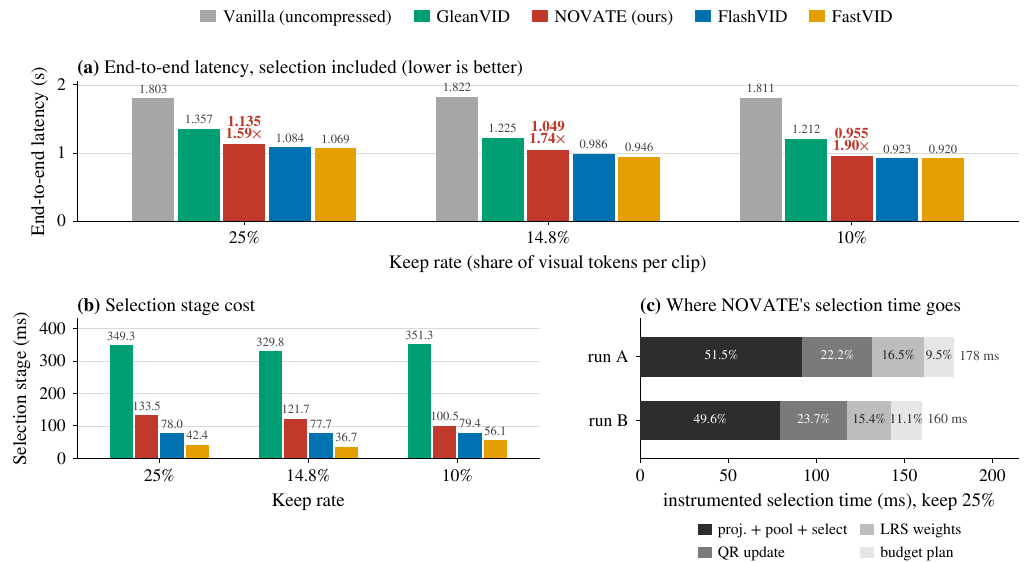}
\caption{Visual companion to Table~\ref{tab:app-latency}: end-to-end
latency on LLaVA-Video-7B ($64$ frames) at $25$, $14.8$ and $10\%$ keep,
with the selection stage and its composition. Panels (a) and (b) are the
values of Table~\ref{tab:app-latency}. Panel (c) uses two instrumented
profiling runs at $25\%$ keep.
(a) Wall-clock latency including selection, with the speedup over the
uncompressed model annotated for NOVATE. (b) Selection-stage time per
method. (c) Composition of NOVATE's selection time at $25\%$ keep from two
instrumented profiling runs (instrumented totals exceed the
un-instrumented selection time because profiling adds synchronization).
NOVATE's selection stage costs $10.5$--$11.8\%$ of end-to-end time, about
half of it the residual projection.}
\label{fig:app-eff}
\end{figure*}

\subsection{Prefill across the frame-scaling study}
\label{sec:app-latency-frames}
We extend the Qwen3-VL measurement to every frame count of the main-paper
frame-scaling study ($32$--$160$ frames) and further to $256$ and $320$ frames
at the fixed $1{,}440$-token budget
(keep rates $50$, $33$, $25$, $20$, $10$, $6.25$ and $5\%$). The protocol is
the one above: one otherwise empty A800-80GB GPU, batch size $1$, one new
token, every method recomputing vision encoding, stages timed with CUDA
synchronization, and the method order rotated per question. Each frame count
includes the uncompressed model at that frame count as the speed-up reference,
NOVATE, GleanVID$^\dagger$, FlashVID and V-CAST. We use a
fixed set of $100$ VideoMME questions. The first three are warmup, and
Table~\ref{tab:app-latency-frames} reports medians over the remaining $97$.
NOVATE, GleanVID$^\dagger$ and V-CAST pass $1{,}224$--$1{,}437$
visual tokens to the LLM (fewer than $1{,}440$ when a video yields fewer
frames), and FlashVID additionally prunes inside the LLM.
Vision encoding is the same for all methods at a given frame count and is
excluded.

\begin{table*}[t]
\centering
\small
\setlength{\tabcolsep}{4pt}
\caption{Prefill on Qwen3-VL-8B across the frame-scaling study (ms, median
over $97$ VideoMME questions, with the compression time in parentheses). Prefill is
compression plus the LLM forward. Vision encoding is common to all methods
and excluded. The last row is the speed-up of NOVATE over the uncompressed
model at the same frame count. \textbf{Bold}: lowest Prefill among the compressors.
FastV prunes inside the LLM and is not listed. Its Prefill is lower up to
$160$ frames ($194$--$365$\,ms), but at $160$ frames it is $5.5$ points less
accurate than NOVATE ($58.2$ against $63.7$).
$^\dagger$Our re-implementation (no official code). Its cost reflects that
implementation.}
\label{tab:app-latency-frames}
\begin{tabular}{@{}lccccccc@{}}
\toprule
Frames (keep) & $32$ ($50\%$) & $48$ ($33\%$) & $64$ ($25\%$) & $80$ ($20\%$) & $160$ ($10\%$) & $256$ ($6.25\%$) & $320$ ($5\%$) \\
\midrule
Vanilla (no compression) & $301$ & $449$ & $595$ & $746$ & $1{,}634$ & $2{,}917$ & $3{,}900$ \\
\midrule
V-CAST & $\mathbf{195}$ ($11$) & $\mathbf{206}$ ($17$) & $264$ ($70$) & $288$ ($89$) & $469$ ($227$) & $711$ ($405$) & $871$ ($507$) \\
FlashVID & $230$ ($53$) & $242$ ($59$) & $266$ ($74$) & $283$ ($84$) & $402$ ($147$) & $545$ ($221$) & $644$ ($277$) \\
GleanVID$^\dagger$ & $373$ ($191$) & $415$ ($227$) & $460$ ($267$) & $516$ ($317$) & $959$ ($717$) & $1{,}970$ ($1{,}666$) & $3{,}010$ ($2{,}648$) \\
\textbf{NOVATE} & $222$ ($40$) & $238$ ($50$) & $\mathbf{255}$ ($62$) & $\mathbf{271}$ ($72$) & $\mathbf{372}$ ($129$) & $\mathbf{501}$ ($205$) & $\mathbf{619}$ ($262$) \\
\midrule
NOVATE speed-up & $1.36\times$ & $1.89\times$ & $2.33\times$ & $2.75\times$ & $4.39\times$ & $5.82\times$ & $6.30\times$ \\
\bottomrule
\end{tabular}
\end{table*}

\begin{table*}[t]
\centering
\small
\setlength{\tabcolsep}{4pt}
\caption{NOVATE and GleanVID$^\dagger$ on Qwen3-VL-8B under the
frame-scaling protocol ($1{,}440$-token budget). Avg.\ is the mean of
VideoMME, LongVideoBench and MLVU on their complete question sets with the
official \textit{lmms-eval} aggregators. Prefill is the median over $97$
VideoMME questions (Table~\ref{tab:app-latency-frames}), with the compression
time in parentheses. Ratio: Prefill of GleanVID$^\dagger$ divided by that of NOVATE. \textbf{Bold}: higher Avg.\ or lower Prefill in each column. $^\dagger$Our re-implementation (no official code).}
\label{tab:app-gleanvid-q3}
\begin{tabular}{@{}llccccccc@{}}
\toprule
 & Frames (keep) & $32$ ($50\%$) & $48$ ($33\%$) & $64$ ($25\%$) & $80$ ($20\%$) & $160$ ($10\%$) & $256$ ($6.25\%$) & $320$ ($5\%$) \\
\midrule
\multirow{2}{*}{Avg.\ (\%)}
 & GleanVID$^\dagger$ & $\mathbf{60.8}$ & $62.1$ & $\mathbf{62.9}$ & $\mathbf{63.0}$ & $63.6$ & $\mathbf{63.6}$ & $\mathbf{63.0}$ \\
 & NOVATE   & $60.6$ & $\mathbf{62.2}$ & $62.4$ & $62.7$ & $\mathbf{63.7}$ & $63.1$ & $62.9$ \\
\midrule
\multirow{3}{*}{Prefill (ms)}
 & GleanVID$^\dagger$ & $373$ ($191$) & $415$ ($227$) & $460$ ($267$) & $516$ ($317$) & $959$ ($717$) & $1{,}970$ ($1{,}666$) & $3{,}010$ ($2{,}648$) \\
 & NOVATE   & $\mathbf{222}$ ($40$) & $\mathbf{238}$ ($50$) & $\mathbf{255}$ ($62$) & $\mathbf{271}$ ($72$) & $\mathbf{372}$ ($129$) & $\mathbf{501}$ ($205$) & $\mathbf{619}$ ($262$) \\
 & ratio    & $1.7\times$ & $1.7\times$ & $1.8\times$ & $1.9\times$ & $2.6\times$ & $3.9\times$ & $4.9\times$ \\
\bottomrule
\end{tabular}
\end{table*}

\paragraph{Results.}
The speed-up of NOVATE over the uncompressed model grows with the number of
frames, from $1.36\times$ at $32$ frames to $6.30\times$ at $320$ frames,
because under the fixed budget the LLM forward of NOVATE grows far more slowly
than the uncompressed forward ($182$ to $357$\,ms against $301$ to
$3{,}900$\,ms). Among the listed compressors,
NOVATE has the lowest median Prefill from $64$ frames on.
Per question it is faster than V-CAST on $95$--$96/97$ questions at $80$ to
$320$ frames and faster than FlashVID on $60$, $75$, $79$ and $76$ of the $97$
questions at $80$, $160$, $256$ and $320$ frames. At $32$ and $48$ frames
V-CAST is faster (NOVATE wins $3/97$ and $32/97$), and at $64$ frames NOVATE is faster on $57/97$ questions.
The compression time of NOVATE grows from $40$ to $262$\,ms between $32$ and
$320$ frames, against $11$ to $507$\,ms for V-CAST and $53$ to $277$\,ms for
FlashVID, and its share of the Prefill rises from $18\%$ to $42\%$. At large
frame counts the selection stage is therefore the larger part of the
remaining cost, which is the projection bottleneck described above.
GleanVID$^\dagger$ has the highest compression time at every frame count,
growing from $191$\,ms to $2.6$\,s.

\paragraph{Accuracy and cost against GleanVID.}
The GleanVID paper also studies
Qwen3-VL-8B at $80$ and $160$ frames under a fixed token budget. We run our
re-implementation of GleanVID (Sec.~\ref{sec:app-gleanvid}) on the
complete VideoMME, LongVideoBench and MLVU sets of the frame-scaling protocol,
with the same frames, token budget, prompts and scorers as NOVATE
(Table~\ref{tab:app-gleanvid-q3}). The two methods reach comparable accuracy.
They are within $0.5$ points of each other at every frame count. GleanVID is
slightly higher at five of the seven frame counts, and at $160$ frames NOVATE
scores $63.7$ against $63.6$. The cost differs far more (Fig.~\ref{fig:app-prefill-glean}).
NOVATE needs $1.7$--$4.9\times$ less Prefill than GleanVID, and its compression
time is $4.3$--$10.1\times$ lower ($129$ against $717$\,ms at $160$ frames,
$262$ against $2{,}648$\,ms at $320$ frames). The gap widens with the frame
count because GleanVID solves its temporal-novelty systems over all preceding
frames, whereas NOVATE computes one history-conditioned residual per frame and
uses it for both allocation and selection. At comparable accuracy, NOVATE
therefore needs $1/2.6$ of the Prefill of our GleanVID re-implementation at
$160$ frames and $1/4.9$ at $320$ frames. No official GleanVID code is released, so Table~3 of
the main paper does not list it, and its ranking statements refer to the
methods listed there.

\subsection{Visualizing end-to-end latency}

\label{sec:app-latency-vis}

Fig.~\ref{fig:app-eff} visualizes the measurements of
Table~\ref{tab:app-latency}: end-to-end latency at the three keep rates
and the composition of the selection stage. Panels (a) and (b) are those of
that table. Panel (c) reports the stage composition from two instrumented
profiling runs. NOVATE takes $1.135$, $1.049$
and $0.955$\,s at $25$, $14.8$ and $10\%$ keep, $1.59$--$1.90\times$
faster than the uncompressed model and $16.4$/$14.4$/$21.2\%$ faster than
GleanVID. The selection
stage accounts for $10.5$--$11.8\%$ of end-to-end time. At $25\%$ keep
about half of it is the residual projection against the growing basis,
about $23\%$ the QR update, $16\%$ the LRS weights and $10\%$ budget
planning. The remaining time is fixed vision-encoding and decoding cost
shared by every method.

\section{Discussion of design choices}
\label{sec:app-design}

\paragraph{Why the feedback statistic is a ratio.}
$\rho_t$ is the unexplained fraction of the frame's debiased energy. A difference
$e_t-\bar e$ is measured in units of the backbone's feature scale. The
correction amplitude then changes with the model, and the clip range
$[g_{\min},g_{\max}]$ no longer means the same thing across backbones. A
ratio is dimensionless, so one clip setting applies to all backbones. The
comparison is against a running average of earlier
frames rather than a fixed threshold because the absolute level of unexplained
energy decays as the retained history grows.

\paragraph{Why the average is an EMA with $\eta=0.5$.}
$\eta=0.5$ gives a half-life of about one frame: long enough that a single
unusual frame does not swing the reference, short enough that a genuine scene
change is picked up within two frames. It is the smallest smoothing that still
averages over a pair of frames.

\paragraph{Why the correction is exponentiated by $\beta$.}
A larger $\beta$ moves $g_t$ further from one for the same ratio
$\rho_t/\bar\rho_{t-1}$, and $\beta=0$ disables the correction. Varying $\beta$
and $\lambda$ together over $\{0.5,1,2\}$, performance is stable across these
settings (MLVU $67.7$--$68.2$, Table~\ref{tab:app-hparam}).

\paragraph{Why the correction is clipped.}
The clip bounds how far a single frame can depart from the plan. Without a
bound, a frame with a large $\rho_t/\bar\rho_{t-1}$ early in the sequence takes
a large share of the total budget, and later frames cannot recover it because
the remainder only shrinks. Widening the range to $[0.25,4]$ gives the same
MLVU within noise, so we keep $[0.5,2]$ as the tighter guard.

\paragraph{How the Gini coefficient enters.}
$\alpha=0.6-0.4G(\boldsymbol\nu)$ maps the inequality of the temporal-change
profile to the size of the uniform reserve: an even profile gives back a nearly
uniform plan, a concentrated one lets the plan concentrate.

\paragraph{Concentration of the plan.}
With the plan in force, the frame receiving the most budget takes a median of
$2.6\times$ the uniform share, while the least
funded frame receives a median of $7$ tokens against a mean of $16$ ($K=1{,}024$ over $64$ frames). This concentration matters for accuracy: replacing the plan with a Dirichlet
random allocation of the same total budget costs $2.1$ points of MLVU ($66.1$ against $68.2$, Table~\ref{tab:app-plansub}). The plan sets the overall allocation, and the closed-loop correction adapts it to the retained history as the video unfolds (Sec.~\ref{sec:app-loop}).

\paragraph{Sequential selection.}
Eq.~(3) of the main paper is solved one frame at a time. Within a frame, given the pool, the
top-$k_t$ choice is exactly optimal (Sec.~\ref{sec:app-dts}). Across frames the procedure is
sequential. The ablation of Sec.~\ref{sec:app-abl} checks the resulting
allocation empirically.

\end{document}